\ifdefined\pdfminorversion\pdfminorversion=7\relax\fi
\documentclass{article}
\usepackage[T1]{fontenc}

\usepackage[expansion=false]{microtype}
\usepackage{graphicx}
\usepackage{subcaption}
\usepackage{booktabs}

\usepackage{hyperref}
\usepackage{xcolor}

\definecolor{AlgStageBlue}{HTML}{3D5FA8}
\providecommand{\AlgStage}[1]{%
    \textcolor{AlgStageBlue}{\textit{#1}}%
}

\usepackage{roboitt-preprint}

\AtBeginDocument{%
  \fancyhead[L,R]{}%
  \fancyfoot[L,R]{}%
  \fancypagestyle{plain}{%
    \fancyhf{}%
    \fancyfoot[C]{\thepage}%
  }%
}

\usepackage{amssymb}
\usepackage{mathtools}
\usepackage{colortbl}

\definecolor{hlrow}{RGB}{237,243,250}

\newcommand{\Replay}{\operatorname{Replay}}
\newcommand{\Rollout}{\operatorname{Rollout}}
\newcommand{\Score}{\operatorname{Score}}

\usepackage{xspace}
\newcommand{\method}{\mbox{\normalfont\scshape RoboITT}\xspace}
\icmltitlerunning{\hbox{\raisebox{0pt}[0pt][0pt]{\resizebox{0.93\textwidth}{!}{It Takes Two: Learning from Replayed Robot Failures via Proactive and Reactive Takeovers}}}}

\newcommand{\paperaffil}[1]{\mbox{\textsuperscript{\arabic{@affil#1}}\,\csname @affilname\arabic{@affil#1}\endcsname}}

\begin{document}
\raggedbottom

\twocolumn[
  \icmltitle{It Takes Two: Learning from Replayed Robot Failures\texorpdfstring{\\}{ }via Proactive and Reactive Takeovers}

  \icmlsetsymbol{corr}{$\dagger$}

  \begin{icmlauthorlist}
    \icmlauthor{Zengyi Wo}{nju,ai}
    \icmlauthor{Yukang Cao}{ai,corr}
    \icmlauthor{Shiyu Zhang}{nju}
    \icmlauthor{Zeyu Lou}{nju,ai}
    \icmlauthor{Chengjing Yuan}{ai}\\
    \icmlauthor{Wende Tan}{imperial,corr}
    \icmlauthor{ZY Cui}{nju}
    \icmlauthor{Jingkang Yang}{ai}
    \icmlauthor{Shiqi Yang}{ai}
    \icmlauthor{Liang Wang}{casia}
    \icmlauthor{Chenyang Si}{nju,ai,corr}
  \end{icmlauthorlist}

  \icmlaffiliation{nju}{Nanjing University}
  \icmlaffiliation{ai}{Action Intelligence}
  \icmlaffiliation{casia}{Institute of Automation, Chinese Academy of Sciences}
  \icmlaffiliation{imperial}{Imperial College London}

  \begin{center}
    \vspace{0.10em}
    \paperaffil{nju}\quad\paperaffil{ai}\par
    \paperaffil{imperial}\quad\paperaffil{casia}\par

    \vspace{0.15em}
    \href{mailto:zengyiwo@gmail.com}{\texttt{zengyiwo@gmail.com}} \quad
    \href{mailto:chenyang.si@nju.edu.cn}{\texttt{chenyang.si@nju.edu.cn}}\par
    {\small Project website: \url{https://wozengyi.github.io/RoboITT/}}
  \end{center}

  \icmlkeywords{Vision-Language-Action Models, Imitation Learning, Post-Training, Robotics}

  \vskip 0.035in
  {\begin{minipage}{\textwidth}
  \centering
  \captionsetup{type=figure}
  \includegraphics[width=0.973\textwidth]{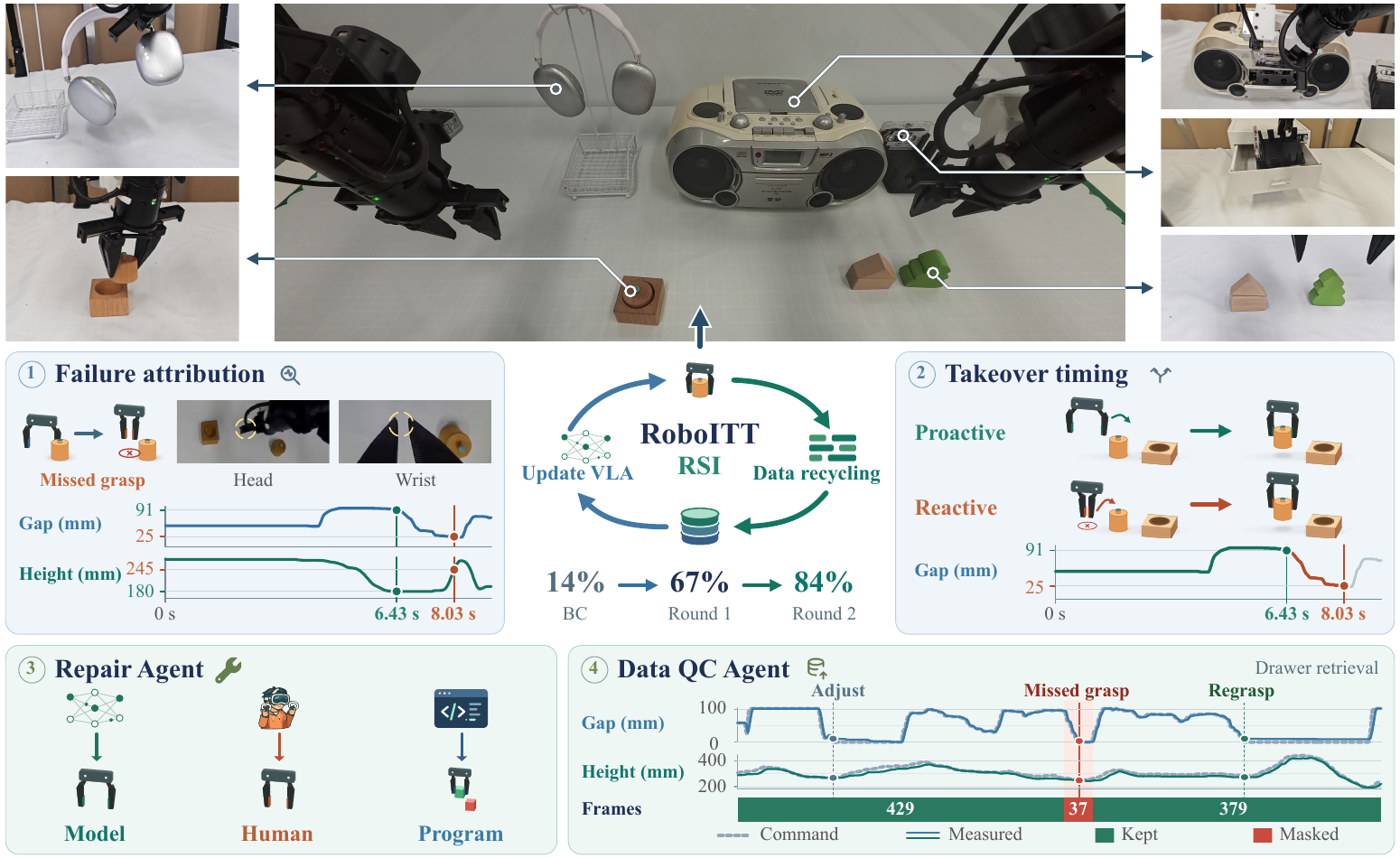}
  \caption{\textbf{Learning to prevent and recover.} Success across five physical tasks rises from 14\% to 67\% and then 84\%. The camera views and peg trajectories illustrate the two takeover timings using separate trials.}
  \label{fig:real-robot-teaser}
\end{minipage}}
  \vskip 0.085in
]

{\begin{NoHyper}\renewcommand\thefootnote{}\footnotetext{\textsuperscript{$\dagger$}Corresponding authors.}\end{NoHyper}}

\begin{abstract}
A failed trial reveals where a vision-language-action (VLA) policy struggles but offers no example of a better action.
We introduce \textbf{\method}, a post-training method that replays a failed trial at two points.
A proactive takeover teaches prevention before the first visible error. A reactive takeover teaches recovery at error onset.
We reset and replay to the selected state. In simulation, the frozen policy or a program supplies new actions. On hardware, the policy or a human takes over.
We mask replayed actions and local defects, train on the remaining segments alongside demonstrations and earlier corrections, and repeat with the updated policy.
Across 50 RoboTwin~2.0 tasks, two rounds raise $\pi_{0.5}$ success from 70.68\% to 83.28\% on Clean and from 43.74\% to 57.14\% on Random.
On five physical tasks, average success rises from 14\% to 67\% in Round~1 and 84\% in Round~2.

\end{abstract}
\clearpage
\section{Introduction}
\vspace{0pt}

\begin{quote}
\vspace{-4pt}
\itshape ``Failure is only the opportunity more intelligently to begin again.'' \hfill --- Henry Ford
\vspace{-4pt}
\end{quote}

In Figure~\ref{fig:real-robot-teaser}, a robot reaches for a peg. Its fingers close and lift away, leaving the peg on the table.
Replaying the approach gives an operator two opportunities to teach the robot what to do.
Before the grasp, the operator can guide the fingers into position.
After the miss, the operator can reopen the gripper, grasp the peg, and complete the insertion.
The same failure can thus teach both prevention and recovery.

Prior efforts offer several ways for a vision-language-action (VLA) policy to learn from trials like this one.
Success-only fine-tuning methods~\citep{yuan2023scaling} reuse the successful trials that the policy completes, while reinforcement learning~\citep{guo2025irevla,li2025simplevlarl} further uses task rewards to update the policy from both successful and failed trials.
A task reward tells us how well a trial went, but it leaves open what the robot should have done differently at the moment it made an error.
An expert can supply that missing action by taking over when the robot begins to struggle and demonstrating how to continue.
Interactive imitation learning~\citep{ross2011reduction,kelly2019hg} uses these demonstrations to train the policy on states it encounters during its own execution.
By the time the expert sees the error, however, the opportunity to prevent it may have passed.
Replaying the recorded actions lets us return to that earlier moment in simulation and on physical hardware.
Agentic-Teacher~\citep{teng2026agenticteacher} uses this approach to generate programs that take over from selected states in failed trials.

Turning a failed trial into useful demonstrations requires three decisions.
The first is \textbf{\textit{when to take over}}.
Intervening early can prevent the robot from entering a state from which recovery is impossible.
Yet when an early intervention succeeds, the policy gets no demonstration of how to finish the task once the error has occurred.
The second is \textbf{\textit{how to recover}}.
Resampling the current policy can reveal a successful action it already knows, but repeated attempts yield few demonstrations in states where the policy rarely succeeds.
In those cases, an external expert may be needed to demonstrate a feasible continuation.
The third is \textbf{\textit{what to supervise}}.
A trajectory can pass a quality check as a whole and still contain actions that led toward failure before takeover or a missed grasp during recovery.
When these actions occur in scenes that look similar to those in clean demonstrations, imitating them can give the policy conflicting targets for what to do next.

We introduce \textbf{\method (It Takes Two)}, a recursive self-improvement (RSI) framework for VLA post-training (Figure~\ref{fig:overview}).
To choose when to intervene, \method reviews a failed trial and locates the first visible sign of error.
It then attempts a recovery from that point and independently searches backward for a nearby state where a different action could prevent the error.
This allows the same trial to yield both kinds of demonstration, even if the earlier intervention succeeds.
For each candidate, we reset the scene, replay the recorded actions up to the selected step, and verify the resulting state.
On either platform the frozen policy can sample a new continuation. In simulation, a program can also check which objects the robot holds and plan the remaining motions. On hardware, a human can take control and demonstrate a correction.

A successful takeover gives \method a candidate demonstration.
To decide which actions to supervise, our method excludes the pre-takeover actions from the training loss and removes ineffective segments, such as a missed grasp, from the continuation.
We train the VLA on the retained corrective actions together with its original demonstrations.
The resulting policy may now encounter difficulties that were poorly represented in the first round.
For example, a policy that often failed to grasp an object had few opportunities to attempt placement.
Once it grasps the object more reliably, placement errors become visible, but its earlier grasp corrections offer little guidance on how to fix them.
\method therefore runs the updated policy again and generates corrections from the failures it now encounters.
Each round adds these corrections to the training pool while retaining those learned in earlier rounds.

We evaluate \method on all 50 bimanual manipulation tasks in RoboTwin 2.0.
Two rounds of post-training raise the success rate of $\pi_{0.5}$ from 70.68\% to 83.28\% on Clean and from 43.74\% to 57.14\% on Random.
The second round adds 3.12 and 4.06 percentage points over the first on Clean and Random, respectively.
We also compare six takeover times in each of 880 paired sweeps across 45 tasks.
Taking over 15 steps before the first visible sign of error yields a branch success rate of 50.34\%, compared with 41.93\% at the observed onset.
The choice of training targets also affects the deployed policy.
Including pre-takeover actions in the training loss reduces first-round Clean success from 80.16\% to 62.64\%.
We also evaluate five physical tasks with 20 trials per task and policy.
The base policy achieves 14\% average success, rising to 67\% after the first update and 84\% after the second.

\section{Related Work}

\paragraph{When to intervene.}
Action chunking and generative policies~\citep{zhao2023learning,chi2023diffusion} enable long sequences of manipulation actions. Generalist VLAs extend this capability across tasks and instructions~\citep{zitkovich2023rt2,ghosh2024octo,kim2024openvla,black2024pi0,intelligence2025pi05}.
Small errors can still compound. Reward-based updates~\citep{guo2025irevla,chen2025conrft,tan2025riptvla,li2025simplevlarl} and rejection sampling~\citep{yuan2023scaling} use trial outcomes to improve the policy.
Interactive imitation learning collects labels on states the learner visits~\citep{ross2011reduction}. Human gating in HG-DAgger~\citep{kelly2019hg} and related intervention methods~\citep{mandlekar2020human,liu2023robot,hoque2021thriftydagger} provide corrective actions during execution.
Replay lets us revisit a state that precedes the first visible error, even when the need to intervene becomes clear only later.

\paragraph{Who supplies corrections.}
Simulation can generate demonstrations for varied scenes~\citep{mandlekar2023mimicgen,chen2025robotwin2}. Recova~\citep{liu2026recova} separates recovery from task execution at deployment, while Agentic-Teacher~\citep{teng2026agenticteacher} uses programs to continue failed trials.
Our simulation programs build on code generation for control~\citep{liang2023code,singh2023progprompt} and spatial reasoning~\citep{huang2023voxposer,huang2024rekep}.
Multimodal diagnosis~\citep{liu2023reflect,duan2025aha}, error memory~\citep{zhu2026agentdebugx}, and refinement from execution feedback~\citep{wang2023voyager,shinn2023reflexion,ma2024eureka} inform how we localize errors and revise programs.
We validate revisions between batches. On hardware a human can supply corrections alongside the frozen policy. A single VLA executes the task at evaluation time.

\paragraph{Which actions to supervise.}
Data selection shapes the distribution of training targets~\citep{belkhale2023data,hejna2025deminf,agia2025cupid}.
Even a successful recovery can contain an empty grasp. We keep the recording for state reconstruction and restrict the loss to valid, contiguous segments after takeover. Experience replay~\citep{rolnick2019experience} lets us retain these segments as the policy encounters new failures.

\section{Preliminaries and Analytical Principles}

In this paper, we study language-conditioned bimanual manipulation.
At each replanning step, the vision-language-action (VLA) policy receives the task instruction $g$, the current multi-view RGB image $I_{t}$, and the proprioceptive state of both arms $q_t$.
Given this context $c_t = (g, I_t, q_t)$, it predicts a chunk of $H$ continuous actions, following action-chunking policies for manipulation~\citep{zhao2023learning,black2024pi0}.
In a demonstration, the next $H$ actions taken by the demonstrator provide the target chunk $A_t = (a_t,\ldots,a_{t+H-1})$.
Specifically, we train the policy to generate these chunks using conditional flow matching~\citep{lipman2023flow}, as in the $\pi_0$ family of VLA policies~\citep{black2024pi0,intelligence2025pi05}.
For each demonstration pair $(c_t, A_t)$, we sample a flow time $\omega$ uniformly from $[0, 1]$ and Gaussian noise $\epsilon$ with the same shape as $A_t$.
The model then predicts the velocity along the linear path between the demonstrated actions and the noise.

\begin{equation}
\begin{aligned}
A_t^\omega &= (1-\omega)A_t + \omega\epsilon,
\qquad U_{\mathrm{FM}} = \epsilon-A_t,\\
\ell(\theta; A_t \mid c_t)
&= \mathbb{E}_{\omega,\epsilon}
\left[
  \left\|v_\theta(A_t^\omega,\omega \mid c_t)
  - U_{\mathrm{FM}}\right\|_2^2
\right],
\end{aligned}
\end{equation}

During autonomous execution, the policy samples 50 actions, executes the first 10, and replans from a new observation.
For each trial, we record the observations and executed actions.
At trial end, the environment reports whether the robot succeeded.

\subsection{From Failed Trials to Corrective Demonstrations}
\label{sec:corrective-demonstrations}
When a trial ends in failure, we use its recorded actions to revisit an intermediate step and try a different continuation.
For a failed trial $\tau$ and a selected step $b$, we reset the simulator to the recorded seed or restore the physical scene to its initial configuration.
The replay program executes the recorded actions preceding $b$. We check the robot configuration, object poses and camera views against the recording at $b$.

We call this procedure \emph{verified replay}.
At the verified state, we discard the policy's remaining queued actions and let a corrective executor continue the task.
This change of control is a takeover, analogous to an expert intervention in interactive imitation learning~\citep{kelly2019hg}.

\paragraph{When to take over?}
Consider a gripper that approaches an object from the wrong angle and closes beside it.
If an executor takes over before the gripper closes, it can adjust the approach and grasp the object.
A successful correction of this kind leaves the policy with no example of what to do once the gripper has already closed on empty space.
Taking over at that later point poses a different problem: if the object is still within reach when the miss becomes visible, the robot can reopen its gripper, realign, and try again.
However, if the gripper has already pushed the object out of reach, an earlier takeover may have been the only chance to complete the task.

These two possibilities motivate the two takeover tracks in \method.
For trial $\tau$, let $\ell_\tau$ be the first step at which the failure attribution procedure identifies an observable sign of the error in the recording.
A \textbf{proactive takeover} searches for an earlier step $b < \ell_\tau$ from which a different action can prevent the error.
A \textbf{reactive takeover} starts at $b = \ell_\tau$ and attempts to finish the task from the state in which the error is already visible.
Figure~\ref{fig:real-robot-teaser} illustrates the actions each intervention can teach. We try the two tracks independently so that an early success does not remove the opportunity to collect a recovery demonstration.

\paragraph{How to recover?}
At either takeover point, the frozen policy can generate a new continuation by sampling a fresh action chunk from the current observation.
If the policy sometimes succeeds from the same state, sampling a new action chunk can yield a successful continuation.
For example, the gripper may approach the object from a slightly different angle and secure a grasp it missed in the original trial.
When the policy rarely succeeds from that state, however, a limited number of retries yields few demonstrations.
In simulation, a state-aware program can inspect the grasp and completed task steps, then plan the remaining actions. On hardware, a human operator can guide the robot from the restored state (Figure~\ref{fig:replay-ui}).

\paragraph{What to supervise?}
A takeover produces a trial with two distinct parts.
The original prefix brings the robot to the selected state, and the executor supplies the actions that follow.
Let $\eta_{\tau,b}^{e}$ denote the continuation produced by executor $e$. The complete trial is
\begin{equation}
\tilde{\tau}_{b,e}
=
\underbrace{\tau_{<b}}_{\text{replayed actions}}
\;\oplus\;
\underbrace{\eta_{\tau,b}^{e}}_{\text{new continuation}}.
\end{equation}
We use the original prefix for replay and exclude its actions from the training loss.
If the executor completes the task, we review its post-takeover actions and select the segments the policy should imitate.
For example, the executor may miss the object on its first reach, then grasp it on the second and complete the placement.
We remove the failed reach and retain the successful grasp and placement as a contiguous training segment.
In this case, the executor takes control at step \(b\), but supervision begins with the second reach.

\section{Methodology}
\label{sec:method}

\begin{figure*}[t]
\centering
\includegraphics[width=\textwidth]{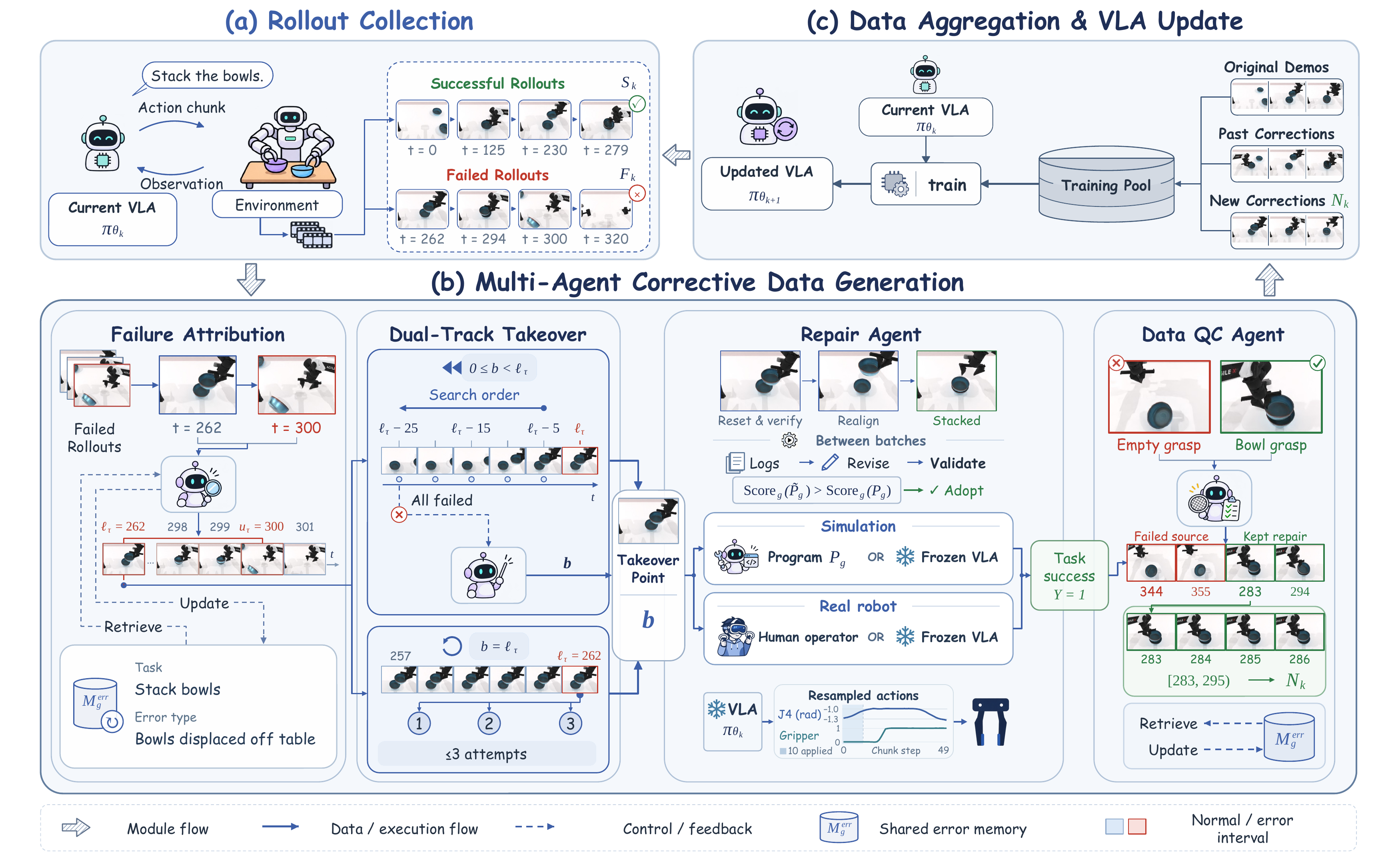}
\caption{\textbf{One round of \method.} (a)~The VLA executes ten actions per chunk before replanning. (b)~We locate the error and test both takeover timings. A frozen model or a program provides corrections in simulation. A model or human does so on hardware. The Repair Agent edits and validates simulation programs between batches. (c)~The VLA learns from the retained segments, earlier corrections and original demonstrations.}
\label{fig:overview}
\end{figure*}

Figure~\ref{fig:overview} and Algorithm~\ref{alg:main} summarize one round. We localize each error, select takeover times and replay the trial to each selected state. Successful continuations supply candidate actions. We keep contiguous segments of useful actions and update the VLA before collecting the next round of failures.

\begin{figure*}[t]
\centering
\includegraphics[width=\textwidth]{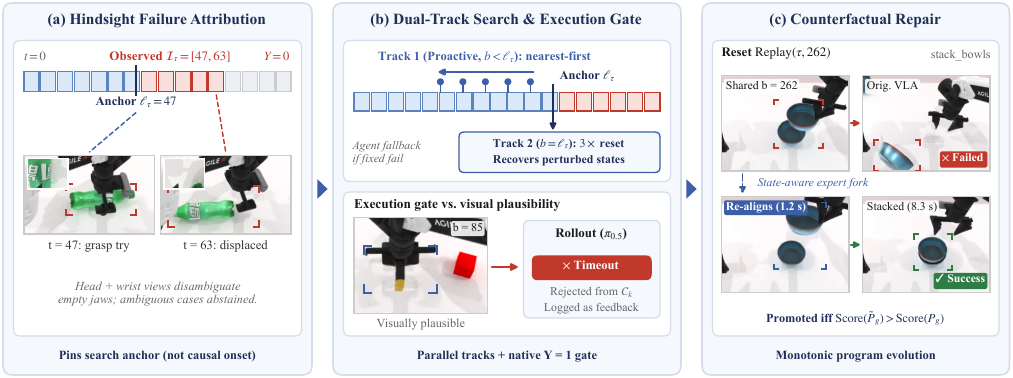}
\caption{\textbf{Offline dual-track corrective generation.} (a)~\emph{Attribution:} multi-view logs in \texttt{adjust\_bottle} pinpoint the error anchor $\ell_\tau$. (b)~\emph{Search \& gate:} Track~1 backtracks ($b<\ell_\tau$) while Track~2 resets at $b=\ell_\tau$; a closed-loop success check ($Y=1$) rejects timeouts (\texttt{beat\_block\_hammer}). (c)~\emph{Repair:} from a verified reset in \texttt{stack\_bowls\_two}, the adapted expert completes the task where the base policy failed.}
\label{fig:dual-track-mech}
\end{figure*}

\subsection{Failure Localization and Verified Replay}
At the start of round $k$, we run the current policy $\pi_{\theta_k}$ and record observations and executed actions. In simulation, we also save the scene seed. We use fixed training seeds, stop at 50 failures or 200 rollouts per task, and reserve separate seeds for evaluation.
The Failure Attribution Agent reviews failed trials offline using multimodal evidence~\citep{liu2023reflect,duan2025aha}.

The agent first scans sparsely sampled frames to narrow the search to a short interval.
It then examines that interval at a higher temporal resolution, consulting additional camera views, object poses, gripper openings, and contact signals as needed.
For example, the main camera may show an object falling, while a wrist view reveals that it began slipping several steps earlier.
If the evidence is ambiguous, the agent sets the trial aside. Otherwise it records an interval $[\ell_\tau,u_\tau]$ and the evidence for its boundaries. The first observable sign of the error, $\ell_\tau$, anchors both tracks.
The Failure Attribution Agent and the Data Quality Control (QC) Agent share a per-task error memory $\mathcal M_g^{\mathrm{err}}$ (Figure~\ref{fig:overview}b). They consult and update it during attribution and segment review, respectively.

\paragraph{Reproducing a selected state.}
In simulation we reset to the original scene seed and replay $\tau_{<b}$. On the robot we restore the initial arrangement, then run the recorded commands up to $b$ using the hardware replay program (Section~\ref{sec:exp-real-world}).
Matching joint positions alone can miss a change in contact. For instance, a gripper can reach the recorded pose while leaving the object on the table. We therefore check the robot and object configurations against the log and camera views at $b$. We discard attempts that fail verification.

\subsection{Proactive and Reactive Takeovers}
\label{sec:takeovers}

\paragraph{Proactive takeover.}
We test candidate steps from nearest to farthest so that a successful correction preserves as much of the original trial as possible.
We first try 5, 10, 15, 20, and 25 control steps before $\ell_\tau$, clipping each index at the beginning of the trial and testing each distinct step once.
At each verified state, the executor attempts to complete the original task.

If none of these candidates yields a successful continuation, the Takeover Selection Agent inspects the pre-error observations, the attribution evidence, and the task's error records.
It can propose up to two additional steps before $\ell_\tau$ that have not yet been tested.
When a proposal depends on an object being held, we check that assumption against the recorded grasp and contact evidence before testing it.
The search stops at the first continuation that passes the environment's task-success check.
If the error is already visible at step zero, only the reactive track applies.

\paragraph{Reactive takeover.}
We allow up to three attempts at $b=\ell_\tau$. Each starts from a fresh replay to the same verified state. The first successful continuation ends the search on this track.

The two tracks run independently.
In particular, finding a successful preventive action does not cancel the attempt to recover at the observed onset.
For a given executor configuration, a failed trial can therefore supply up to two successful continuations, one per track.
These become candidates for segment-level supervision. Figure~\ref{fig:dual-track-mech}b illustrates candidate testing, and Fig.~\ref{fig:dual-track-mech}c compares continuations from the same reset state.

\subsection{Corrective Action Generation}

\label{sec:continuations}

The takeover time $b$ and the executor $e$ are separate choices. Both tracks support \emph{Model} and \emph{Program} in simulation, and \emph{Model} and \emph{Human} on the physical robot.

\paragraph{Model takeover.}
A failed trial records one sequence of actions sampled by the VLA.
To try a different continuation, we discard any actions still queued at step $b$ and query the frozen policy again with the current images, proprioception, and original instruction.

A fresh noise sample gives the policy another opportunity to choose an effective action, such as approaching an object from a different angle.
It then resumes its usual cycle of chunk execution and replanning until the trial ends.

\paragraph{Program takeover in simulation.}
Building on programmatic robot policies~\citep{liang2023code}, a task program provides another source of corrections when the policy rarely samples a successful continuation.
To take over midway through a trial, the program must first determine which parts of the task are already complete.
It checks the current object poses, joint configurations, gripper openings, and contacts.
For example, if the robot already holds the object securely, the program preserves the grasp and plans the remaining placement.
If the object has slipped free, it computes a new grasp target from the object's current pose before proceeding.
In both cases, planning starts from the robot's current joint configuration.

In the two-can task, for example, the program leaves the first can in the box and plans only the second placement. It updates the grasp target if the remaining can moves. Appendix~\ref{app:planner-feedback} documents this behavior alongside arm yielding and grasp preservation (Figures~\mbox{\ref{fig:app-yielding}--\ref{fig:app-can-refresh}}).

\paragraph{Repair Agent.}
The program stays fixed within a collection batch. Between batches the Repair Agent reviews planning failures, contacts and outcomes. It edits the task program $P_g$ and runs both the revision $\tilde P_g$ and the current version on the same fixed 20\% held-out split for task $g$. The agent adopts the revision only if it solves more cases, i.e., $\Score_g(\tilde P_g)>\Score_g(P_g)$. The VLA weights stay fixed during collection.

\paragraph{Human takeover on hardware.}
At the verified step, the operator takes control of the arms and completes the task by teleoperation. We record the commands and camera views for segment review, just as for a model takeover.

\subsection{Segment-Level Supervision}
A successful takeover can include a failed attempt.
When opening a drawer, for example, the robot may close its gripper beside the handle and pull back empty.
It then reaches for the handle again, grasps it, and pulls the drawer open.
If we use the whole continuation for imitation, the empty pull becomes a training target alongside the actions that opened the drawer.
The Data QC Agent uses the prefix as context and marks ineffective actions from $b$ onward. In this example it excludes the missed grasp and empty pull, then retains the second approach, grasp and pull as one contiguous training segment.

These intervals determine how we construct action chunks for training.
The recorded prefix receives no supervision.
For a chunk starting at step $t$ in a retained interval $[p,q)$, only action offsets within that interval contribute to the loss.
For each offset $\delta$ we use the binary mask
\begin{equation}
w_{t,\delta}
=
\mathbf{1}\!\left\{p \leq t+\delta < q\right\},
\quad 0\leq\delta<H.
\label{eq:segment-mask}
\end{equation}

For a 50-action chunk starting eight steps before the end of a segment, only the first eight targets contribute to the loss. We pad the remaining offsets and give them zero weight. This rule prevents a chunk from joining motions across an excluded interval, even when valid actions resume. Appendix~\ref{app:planner-feedback} illustrates the mask in simulation (Figure~\ref{fig:segment-qc-insight}). Section~\ref{sec:physical-curation} gives a hardware example.

We apply this procedure to the successful continuations collected in round $k$.
After deduplication, the retained segments form $\mathcal N_k$, a set of corrective demonstrations derived from the current policy's failures.
Each action chunk carries its segment mask $w_t$ into training, so the boundaries identified during review determine which actions contribute to the policy update.

\subsection{Iterative Policy Updates}
The new demonstrations in $\mathcal N_k$ show how to prevent or recover from errors encountered by $\pi_{\theta_k}$ in the current round.
The original demonstrations cover ordinary task execution, while corrections from earlier rounds cover errors encountered by previous versions of the policy.
To train the same VLA on all three sources, we add $\mathcal N_k$ to the existing training pool. This update follows the dataset aggregation principle of collecting supervision on states encountered by the learner~\citep{ross2011reduction}.
\begin{equation}
\mathcal D_{\mathrm{pool}}^{(k)}
=
\mathcal D_{\mathrm{demo}}
\cup
\bigcup_{i=0}^{k}\mathcal N_i.
\label{eq:corrective-pool}
\end{equation}

We initialize the update from $\theta_k$ and sample action chunks from the pool. In particular, Round~2 starts from the policy learned in Round~1.
The sampling distribution $\mathcal P_k$ controls how often a chunk comes from the original demonstrations, earlier corrections, or the current round.
Within each sampled chunk, the mask determines which actions are supervised.
Valid demonstration actions receive unit weight, and corrective chunks use the mask assigned during segment selection.
We average the flow-matching loss over the valid offsets in each chunk.
\begin{equation}
\begin{aligned}
\ell_{t,\delta}(\theta)
&=
\mathbb{E}_{\omega,\epsilon}\!\left[
  \left\|
    v_\theta^{(\delta)}(A_t^\omega,\omega\mid c_t)
    - U_{\mathrm{FM}}^{(\delta)}
  \right\|_2^2
\right],\\
L_k(\theta)
&=
\mathbb{E}_{(c_t,A_t,w_t)\sim\mathcal P_k}\!\left[
  \frac{
    \sum_{\delta=0}^{H-1}w_{t,\delta}\,\ell_{t,\delta}(\theta)
  }{
    \sum_{\delta=0}^{H-1}w_{t,\delta}
  }
\right].
\end{aligned}
\label{eq:vla-sft-masked}
\end{equation}
We then run the updated policy $\pi_{\theta_{k+1}}$ on the training tasks again.
Even on the same scene seeds, correcting one error can expose another.
A policy that often misses the initial grasp has few opportunities to reveal a placement error.
Once it grasps the object more reliably, its rollouts reveal which placements still fail and provide the recorded states needed to try new takeovers.
These trials supply the next round of corrections, while the earlier grasp corrections remain in the training pool.

\section{Experiments}

We study all 50 bimanual tasks in RoboTwin~2.0~\citep{chen2025robotwin2} and five tasks on hardware (Section~\ref{sec:exp-real-world}). We ask five questions.
\begin{list}{}{\setlength{\leftmargin}{2.5em}\setlength{\labelwidth}{2.1em}\setlength{\labelsep}{0.4em}\setlength{\itemsep}{2pt}\setlength{\topsep}{4pt}\setlength{\parsep}{0pt}}
    \item[\textbf{RQ1}] How does takeover timing affect success?
    \item[\textbf{RQ2}] Which executor supplies useful corrections?
    \item[\textbf{RQ3}] Which actions and data sources should we replay or supervise?
    \item[\textbf{RQ4}] Does filtering local defects help?
    \item[\textbf{RQ5}] What does a second round add?
\end{list}

\begingroup
\setcounter{topnumber}{1}
\setlength{\parskip}{3.25pt plus .5pt minus .5pt}
\setlength{\textfloatsep}{9.5pt plus 1pt minus 1pt}
\setlength{\dbltextfloatsep}{10pt plus 1pt minus 1pt}
\setlength{\dblfloatsep}{6pt plus 1pt minus 1pt}
\captionsetup{skip=4pt}
\fontsize{10}{11.7}\selectfont

\subsection{Experimental Settings}

\paragraph{Evaluation protocol.}
We use the ALOHA--AgileX platform~\citep{zhao2023learning} and the official \texttt{demo\_clean} demonstrations ($\mathcal{D} \equiv \mathcal{D}_{\mathrm{demo}}$). Each VLA acts autonomously from local observations~$c_t$ without runtime agents or executors. In simulation, we evaluate each policy on 100 trials per task in each regime. \texttt{Clean} uses canonical scenes and seen instructions. \texttt{Random} uses unseen instructions and varies background textures, distractors, lighting, and table height. Tables~\ref{tab:main-results}--\ref{tab:sampling} average success rates (\%) equally across all 50 tasks. \texttt{Avg.}\ gives equal weight to both regimes. We report gains in percentage points (pp).

\paragraph{Baselines and variants.}
The \texttt{Base} policy uses behavioral cloning with $\pi_{0.5}$~\citep{intelligence2025pi05} on $\mathcal D$. All first-round runs start from this checkpoint.
Rejection-sampling fine-tuning (\texttt{RFT})~\citep{yuan2023scaling} uses only successful autonomous trials $\mathcal S_0$.
Our dual-track variants use corrections from the frozen policy (\texttt{Self-R1}), a state-aware program (\texttt{Cap-R1}), or both (\texttt{Hyb-R1}). We collect new failures with \texttt{Hyb-R1} and continue training from its weights to obtain \texttt{Hyb-R2}. The latter samples demonstrations and both rounds of corrections at their natural frequencies.

\paragraph{Implementation.}
All policies use flow matching~\citep{lipman2023flow} and chunks of $H=50$ actions. The four offline agents use GPT-6~Sol~\citep{openai2026gpt6sol}. No agent runs during policy evaluation. Per failure and executor we retain at most one success per track. Multiple attempts may be needed.

We train \texttt{Base} for 60,000 steps, warming up linearly over 1,000 steps to $2.5\times10^{-5}$ and decaying to $2.5\times10^{-6}$ on a cosine schedule. Each simulation post-training run uses 20,000 steps, a fresh optimizer, a fixed learning rate of $2.5\times10^{-6}$, a global batch of 256 chunks and an exponential moving average (EMA) with decay 0.99. This gives 5.12 million sampled chunks per run.

For demonstration replay in simulation, $\mathcal D^\dagger$ excludes a small number of outlier trajectories from $\mathcal D$. We apply segment-level QC to corrections, except in the \texttt{w/o~QC} ablation. The physical protocol also evaluates QC on initial demonstrations (Section~\ref{sec:exp-real-world}).

\subsection{Experimental Results}

\subsubsection{Overall Performance (RQ2, RQ5)}

Table~\ref{tab:main-results} reports closed-loop success rates across all 50 tasks by training stage.

\begin{table}[t]
\centering
\footnotesize
\caption{\textbf{Success on 50 RoboTwin~2.0 tasks (\%).} $\mathcal N_{\cdot}^{0}$ and $\mathcal N_{\cdot}^{1}$ denote Round~1 and Round~2 corrections from the specified source. Each update uses 20,000 steps. Best scores are \textbf{bold} and runners-up are \underline{underlined}.}
\label{tab:main-results}
\setlength{\tabcolsep}{4.42pt}
\renewcommand{\arraystretch}{1.08}
\begin{tabular}{llrrr}
\toprule
Data & Method & Clean $\uparrow$ & Random $\uparrow$ & Avg. $\uparrow$ \\
\midrule
\multicolumn{5}{l}{\textit{Base behavioral cloning (60k steps on $\mathcal{D}$)}} \\
$\mathcal{D}$ & Base ($\pi_{0.5}$) & 70.68 & 43.74 & 57.21 \\
\midrule
\multicolumn{5}{l}{\textit{Round 1 (+20k constant-LR steps from Base)}} \\
$\mathcal{S}_0$ & RFT & 55.24 & 38.40 & 46.82 \\
$\mathcal{D}^{\dagger}, \mathcal{N}_{\mathrm{self}}^{0}$ & Self-R1 & 73.20 & 43.88 & 58.54 \\
$\mathcal{D}^{\dagger}, \mathcal{N}_{\mathrm{exp}}^{0}$ & Cap-R1 & 78.24 & \underline{54.28} & 66.26 \\
$\mathcal{D}^{\dagger}, \mathcal{N}_{\mathrm{hyb}}^{0}$ & Hyb-R1 & \underline{80.16} & 53.08 & \underline{66.62} \\
\midrule
\multicolumn{5}{l}{\textit{Round 2 (+20k constant-LR steps from Hyb-R1)}} \\
\rowcolor{hlrow}
$\mathcal{D}^{\dagger}, \mathcal{N}_{\mathrm{hyb}}^{0}, \mathcal{N}_{\mathrm{hyb}}^{1}$ & \textbf{Hyb-R2} & \textbf{83.28} & \textbf{57.14} & \textbf{70.21} \\
\bottomrule
\end{tabular}
\end{table}

\begin{figure*}[!t]
\centering
\includegraphics[width=.975\linewidth]{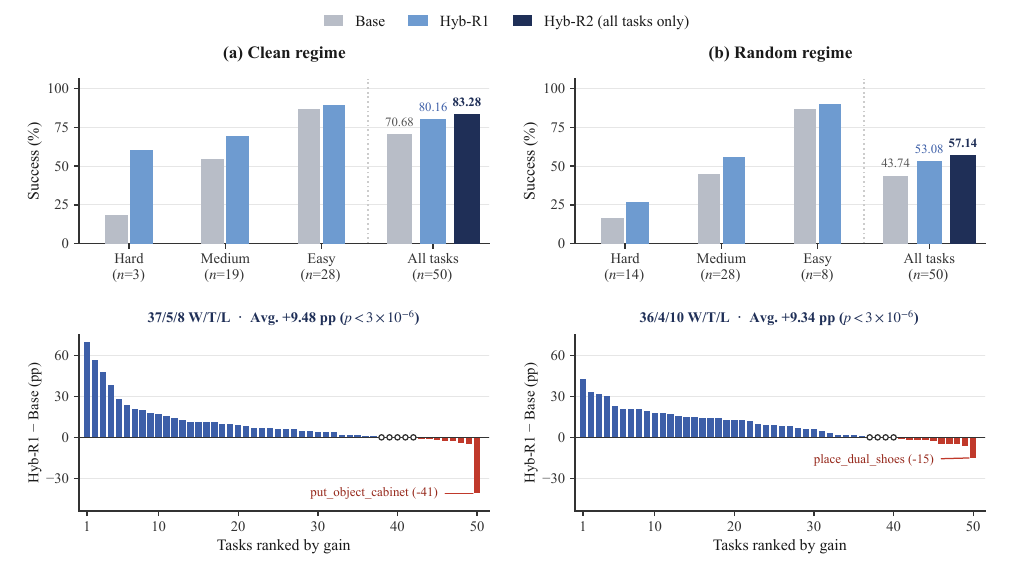}
\caption{\textbf{Success by difficulty and task-level gains.} Top panels group tasks by \texttt{Base} success (hard $<30\%$, medium $30$--$70\%$, easy $>70\%$). The all-task bars use Table~\ref{tab:main-results}. Here $n$ counts tasks. Bottom panels show \texttt{Hyb-R1} gains over \texttt{Base} in blue, losses in red and ties as open circles.}
\label{fig:p0-task-gains}
\end{figure*}

\paragraph{Corrective action sources (RQ2).}
In Table~\ref{tab:main-results}, \texttt{Self-R1} improves over \texttt{Base} by 2.52~pp on \texttt{Clean} but only 0.14~pp on \texttt{Random}. On \texttt{Clean}, failures often stem from sampling variance near feasible contact modes where resampling uncovers valid continuations, whereas under \texttt{Random} domain shifts ($v \approx 0$), a finite retry budget yields few successes and cannot synthesize out-of-support recoveries.

With the same initialization and training budget, \texttt{Cap-R1} adds 7.56~pp on \texttt{Clean} and 10.54~pp on \texttt{Random} over \texttt{Base}. Because the program plans from object poses rather than visual appearance, it bypasses visual shift to inject out-of-support recoveries, yielding its largest \texttt{Random} gains on tasks with low baseline success (Figure~\ref{fig:p0-mechanisms}b).

Combining both sources, \texttt{Hyb-R1} leads Round~1 on average: it outperforms \texttt{Cap-R1} by 1.92~pp on \texttt{Clean} while trailing it by 1.20~pp on \texttt{Random}, where \texttt{Cap-R1} ranks first. Self-takeover suffixes match the base policy's kinematics on canonical scenes while slightly diluting the gradient share of out-of-support programmatic recoveries under the fixed 20k-step budget.

\paragraph{Task-level gains in Round~1.}
Figure~\ref{fig:p0-task-gains} shows how gains vary across the 50 tasks. Compared with \texttt{Base}, \texttt{Hyb-R1} improves on 37 tasks in \texttt{Clean} and 36 in \texttt{Random}. The largest drops are 41~pp on \texttt{put\_object\_cabinet} (\texttt{Clean}) and 15~pp on \texttt{place\_dual\_shoes} (\texttt{Random}). Table~\ref{tab:repro-stats} in Appendix~\ref{app:repro} reports 95\% paired bootstrap confidence intervals (CIs) and Wilcoxon tests ($p < 3\times 10^{-6}$ for \texttt{Hyb-R1} vs.\ \texttt{Base} in both regimes).

\paragraph{A second round of corrections (RQ5).}
Starting from \texttt{Hyb-R1}, \texttt{Hyb-R2} adds a further 3.12~pp on \texttt{Clean} and 4.06~pp on \texttt{Random}, bringing overall average success 13.00~pp above \texttt{Base}. Resolving early approach and grasp bottlenecks in Round~1 shifts closed-loop state visitation deeper into multi-stage manipulation, exposing a new frontier of downstream failures (e.g., mid-task re-alignment, bimanual interference, and placement errors) that Round~2 directly targets while retaining Round-1 fixes; Section~\ref{sec:exp-params} isolates the contribution of replay.

\begin{figure*}[t]
  \centering
  \includegraphics[width=.945\textwidth]{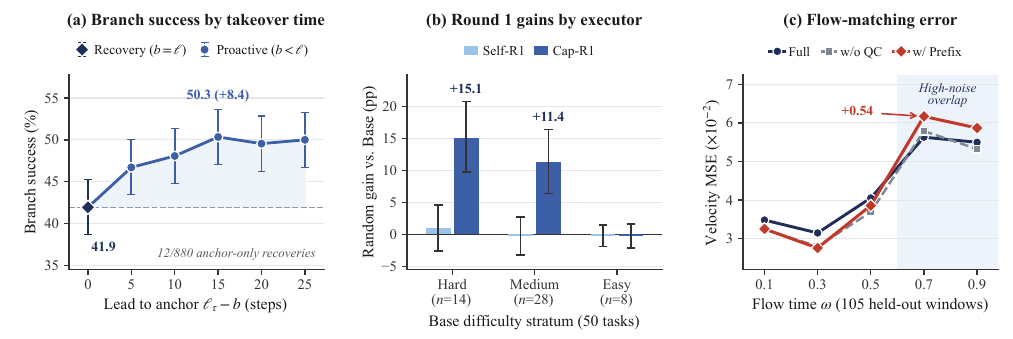}
  \caption{\textbf{Empirical mechanism diagnostics.} (a)~Branch success (95\% Wilson CIs) across 880 paired six-offset sweeps on 45 tasks. (b)~Round-1 \texttt{Random} gains over \texttt{Base} by difficulty (50 tasks, 95\% bootstrap CIs). (c)~Velocity MSE across flow time $\omega$ on 105 held-out suffix windows (39 tasks); shading marks high-noise overlap (\texttt{Full}: \texttt{Hyb-R1}).}
  \label{fig:p0-mechanisms}
\end{figure*}

\subsubsection{Takeover Timing Across Rounds (RQ1)}

In simulation, the same task program supplies corrections for all three timing variants. After verified replay, the program takes over at error onset ($b=\ell_\tau$) in \texttt{React.}\ and earlier ($b<\ell_\tau$) in \texttt{Pro.} The \texttt{Dual} variant collects corrections at both timings.

Round~1 starts from \texttt{Base}. Round~2 starts from \texttt{Hyb-R1} and adds only program corrections in the new round. This distinguishes the timing comparison from \texttt{Hyb-R2}, which also adds model corrections.
The two single tracks yield similar amounts of corrective data in practice. All runs use 20,000 updates. Pooling both tracks can increase both data volume and the range of states covered, so the comparison measures their combined effect.

\begin{table}[t]
\centering
\footnotesize
\caption{\textbf{Takeover timing in simulation (\%).} All variants use program corrections and the same update budget. Within each round the best result is \textbf{bold} and the runner-up is \underline{underlined}.}
\label{tab:timing}
\setlength{\tabcolsep}{10.5pt}
\renewcommand{\arraystretch}{1.08}
\begin{tabular}{lrrr}
\toprule
Timing Config. & Clean $\uparrow$ & Random $\uparrow$ & Avg.\ $\uparrow$ \\
\midrule
\multicolumn{4}{l}{\textit{Round 1 (from Base: 70.68 / 43.74 / 57.21)}} \\
Pro. & 75.08 & \underline{52.12} & 63.60 \\
React. & \underline{78.16} & 50.92 & \underline{64.54} \\
\rowcolor{hlrow}
\textbf{Dual} & \textbf{78.24} & \textbf{54.28} & \textbf{66.26} \\
\midrule
\multicolumn{4}{l}{\textit{Round 2 (from Hyb-R1: 80.16 / 53.08 / 66.62)}} \\
Pro. & 80.32 & 55.44 & 67.88 \\
React. & \underline{80.44} & \underline{56.04} & \underline{68.24} \\
\rowcolor{hlrow}
\textbf{Dual} & \textbf{82.56} & \textbf{56.84} & \textbf{69.70} \\
\bottomrule
\end{tabular}
\end{table}

\paragraph{Timing effects vary across conditions.}
In Round~1, \texttt{React.}\ leads \texttt{Pro.}\ on \texttt{Clean} by 3.08~pp, while \texttt{Pro.}\ leads on \texttt{Random} by 1.20~pp; in Round~2, \texttt{React.}\ leads on both by less than one point. These differences reflect complementary mechanisms: \texttt{React.}\ concentrates supervision directly on already-perturbed states ($b=\ell_\tau$) to stabilize locally recoverable contact errors, whereas \texttt{Pro.}\ intervenes before irreversible divergence ($b<\ell_\tau$), rescuing episodes across harder \texttt{Random} corridors where post-error recovery is no longer feasible.

Compared with the stronger single track, \texttt{Dual} raises average success by 1.72~pp in Round~1 (driven mainly by a 2.16~pp gain on \texttt{Random}) and by 1.46~pp in Round~2 (Table~\ref{tab:timing}), bridging both preventive rerouting and reactive recovery.

\subsection{Ablation Study (RQ2, RQ3, RQ4)}

All variants in Table~\ref{tab:ablation} start from \texttt{Base}. The full model uses $\mathcal D^\dagger$ and curated corrections. We compare it with unfiltered suffixes (\texttt{w/o~QC}), supervision on the replayed prefix as well as the suffix (\texttt{w/~Prefix}), and two variants trained on corrections without demonstrations. We also include \texttt{RFT}, which uses only autonomous successes.

\begin{table}[t]
\centering
\footnotesize
\caption{\textbf{Ablation on supervision composition (RQ3) and segment QC (RQ4), in percent.} All variants share \texttt{Base} initialization and the matched 20k-step budget. Best in \textbf{bold}, second~\underline{underlined}.}
\label{tab:ablation}
\setlength{\tabcolsep}{9.58pt}
\renewcommand{\arraystretch}{1.08}
\begin{tabular}{lrrr}
\toprule
Ablation Variant & Clean $\uparrow$ & Random $\uparrow$ & Avg.\ $\uparrow$ \\
\midrule
\multicolumn{4}{l}{\textit{With demonstration replay}} \\
\rowcolor{hlrow}
\textbf{Hyb-R1 (Full)} & \textbf{80.16} & \underline{53.08} & \textbf{66.62} \\
w/o QC & \underline{76.92} & 51.16 & 64.04 \\
w/ Prefix & 62.64 & 46.44 & 54.54 \\
\midrule
\multicolumn{4}{l}{\textit{Without demonstration replay}} \\
w/o Demo & 75.72 & \textbf{53.24} & \underline{64.48} \\
w/o Demo + Prefix & 59.64 & 44.44 & 52.04 \\
RFT & 55.24 & 38.40 & 46.82 \\
\bottomrule
\end{tabular}
\end{table}

\begin{table}[t]
\centering
\footnotesize
\caption{\textbf{Round~2 replay from Cap-R1 (\%).} \texttt{Rew-1} and \texttt{Rew-2} sample demonstrations, earlier corrections and new corrections in ratios of 40:30:30 and 30:30:40, respectively.}
\label{tab:sampling}
\setlength{\tabcolsep}{11.35pt}
\renewcommand{\arraystretch}{1.08}
\begin{tabular}{lrrr}
\toprule
Replay Config. & Clean $\uparrow$ & Random $\uparrow$ & Avg.\ $\uparrow$ \\
\midrule
Cap-R1 & 78.24 & \underline{54.28} & 66.26 \\
\midrule
No-Rep & 78.64 & 52.64 & 65.64 \\
Uni-Rep & 79.36 & 53.60 & 66.48 \\
Rew-1 & \underline{80.72} & \underline{54.28} & \underline{67.50} \\
\rowcolor{hlrow}
\textbf{Rew-2} & \textbf{80.88} & \textbf{54.36} & \textbf{67.62} \\
\bottomrule
\end{tabular}
\end{table}

\setcounter{dbltopnumber}{2}
\begin{table*}[!t]
\centering
\caption{\textbf{Success on the physical robot.} We run 20 trials per task and policy. React.\ adapts HG-DAgger~\citep{kelly2019hg} to human takeover at error onset after replay. Pro.\ uses earlier human takeover. Self uses the model. QC filters defects. Round~2 builds on Round~1.}
\label{tab:real_world_peg}
{\footnotesize
\setlength{\tabcolsep}{6.12pt}
\renewcommand{\arraystretch}{1.05}
\resizebox{\textwidth}{!}{\begin{tabular}{lcccccccccc}
\toprule
 & \multicolumn{4}{c}{Training components} & \multicolumn{6}{c}{Success rate (\%) $\uparrow$} \\
\cmidrule(lr){2-5}\cmidrule(l){6-11}
Method & QC & React. & Pro. & Self & \shortstack{Peg\\insertion} & Headphones & \shortstack{Building\\blocks} & \shortstack{Drawer\\retrieval} & \shortstack{Cassette\\player} & Avg. \\
\midrule
$\pi_{0.5}$ BC &  &  &  &  & 5 (1/20) & 35 (7/20) & 10 (2/20) & 10 (2/20) & 10 (2/20) & 14 \\
\texttt{+QC} & $\checkmark$ &  &  &  & 10 (2/20) & 50 (10/20) & 15 (3/20) & 15 (3/20) & 20 (4/20) & 22 \\
+ HG-DAgger (Reactive) & $\checkmark$ & $\checkmark$ &  &  & 25 (5/20) & 65 (13/20) & 40 (8/20) & 30 (6/20) & 45 (9/20) & 41 \\
+ Proactive & $\checkmark$ &  & $\checkmark$ &  & 40 (8/20) & 65 (13/20) & 40 (8/20) & 35 (7/20) & 25 (5/20) & 41 \\
+ Dual track & $\checkmark$ & $\checkmark$ & $\checkmark$ &  & 45 (9/20) & 65 (13/20) & 50 (10/20) & 50 (10/20) & 60 (12/20) & 54 \\
\midrule
RoboITT (Round~1) & $\checkmark$ & $\checkmark$ & $\checkmark$ & $\checkmark$ & 55 (11/20) & 85 (17/20) & 60 (12/20) & 65 (13/20) & 70 (14/20) & 67 \\
\rowcolor{hlrow}
\textbf{RoboITT (Round~2)} & $\checkmark$ & $\checkmark$ & $\checkmark$ & $\checkmark$ & \textbf{85 (17/20)} & \textbf{90 (18/20)} & \textbf{80 (16/20)} & \textbf{80 (16/20)} & \textbf{85 (17/20)} & \textbf{84} \\
\bottomrule
\end{tabular}}
\par}
\end{table*}
\begin{figure*}[!t]
  \centering
  \begin{subfigure}[b]{.358\linewidth}
    \centering
    \includegraphics[width=\linewidth]{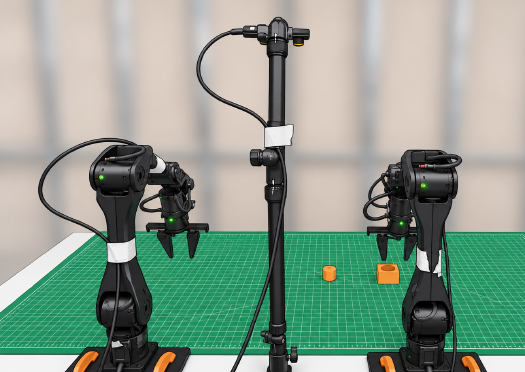}
    \caption{Physical setup.}
    \label{fig:real-world-setup}
  \end{subfigure}\hfill
  \begin{subfigure}[b]{.622\linewidth}
    \centering
    \includegraphics[width=\linewidth]{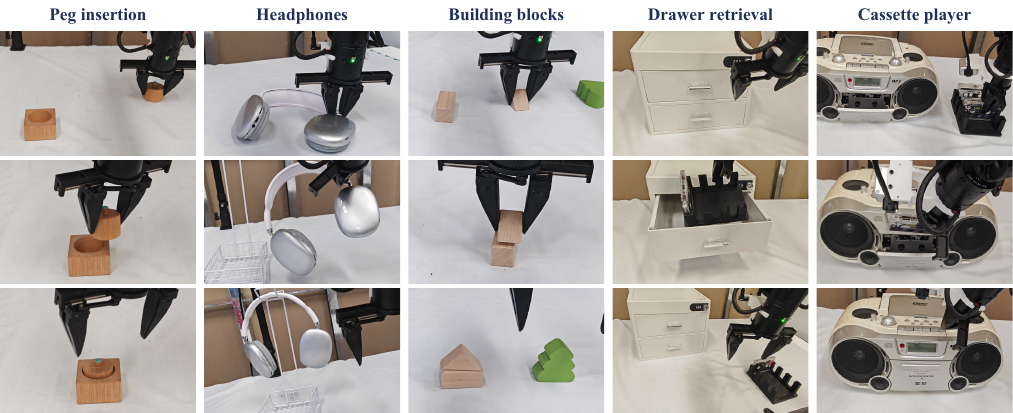}
    \caption{Five real-world tasks.}
    \label{fig:real-sequences}
  \end{subfigure}
  \caption{\textbf{Real-robot setup and five manipulation tasks.} The robot has a head-mounted stereo pair and a camera on each wrist. Each column in (b) shows one task from top to bottom. Appendix~\ref{app:real-robot} illustrates recovery and defines task completion.}
\end{figure*}

\begingroup
\fontsize{10}{11.25}\selectfont
\paragraph{Prefix supervision (RQ3).}
\looseness=-1 Adding prefix supervision degrades both regimes substantially: by 17.52~pp (\texttt{Clean}) and 6.64~pp (\texttt{Random}) with demonstration replay, and by 16.08~pp and 8.80~pp without it (Table~\ref{tab:ablation}). Under overlapping observations, failed-approach prefixes conflict with valid flow-matching targets---inflating velocity prediction error in the high-noise band ($\omega \in [0.6, 1.0]$, Figure~\ref{fig:p0-mechanisms}c) where ODE errors compound at contact bottlenecks---while also reducing the share of updates devoted to corrective suffixes.

\paragraph{Demonstrations and corrective suffixes (RQ3).}\hfill\break
\looseness=-1 Whereas \texttt{RFT} falls well below \texttt{Base} by reinforcing only already-easy rollouts, training on corrective suffixes alone (\texttt{w/o~Demo}) yields a large improvement in both regimes by covering failure-prone states underrepresented in~$\mathcal S_0$. Adding demonstration replay raises \texttt{Clean} by 4.44~pp while leaving \texttt{Random} nearly unchanged ($-0.16$~pp), indicating that demonstrations preserve canonical precision whereas corrective suffixes drive randomized transfer.

\paragraph{Segment-level quality control (RQ4).}
\looseness=-1 We compare the full model and \texttt{w/o~QC} with two-sided Wilcoxon signed-rank tests on success rates paired by task (Table~\ref{tab:repro-stats}). QC adds 3.24~pp on \texttt{Clean} ($p=0.0153$) and 1.92~pp on \texttt{Random} ($p=0.104$). Only the \texttt{Clean} gain is statistically significant at $\alpha=0.05$. This comparison cannot isolate the effect of removing defective actions from that of changing segment lengths~\citep{belkhale2023data}.

\endgroup
\paragraph{Program evolution (Evo, RQ2).}\hfill\break
In \texttt{Cap-R1 w/o~Evo}, the Repair Agent still handles takeovers using the initial task programs, which remain fixed across batches. Allowing the agent to revise and validate these programs between batches raises success on the 50 \texttt{Clean} tasks from 76.26\% to 78.24\% ($+1.98$~pp).

\subsection{Diagnostics (RQ1--RQ3)}

\paragraph{Timing and coverage.}
Across 880 paired sweeps, branch success rises from 41.93\% at error onset to 46.70--50.34\% at the five earlier offsets, peaking 15 steps before onset (Figure~\ref{fig:p0-mechanisms}a). In 12 sweeps, only the attempt at onset succeeds.

\paragraph{Task difficulty.}
On \texttt{Random}, \texttt{Cap-R1} gains 15.07~pp on hard tasks (95\% CI $[9.79,20.79]$) and 11.36~pp on medium tasks ($[6.39,16.39]$). The \texttt{Self-R1} gains are 1.07~pp (95\% CI $[-2.57,4.64]$) and $-0.21$~pp, respectively. Its intervals include zero in every group (Figure~\ref{fig:p0-mechanisms}b).
\par

\paragraph{Velocity prediction.}
On 105 held-out suffix windows from 39 tasks, prefix supervision yields no excess MSE at $\omega\leq0.5$. The increase over $\omega\in[0.6,1.0]$ is $4.55\times10^{-3}$ (95\% CI $[0.02,9.88]\times10^{-3}$) and peaks at $5.40\times10^{-3}$ at $\omega=0.7$ (95\% CI $[0.50,11.11]\times10^{-3}$, Figure~\ref{fig:p0-mechanisms}c). This open-loop MSE averages contact and free-space motion and varies little between $\mathcal D$ and $\mathcal D^\dagger$. It cannot establish which errors cause failures in closed-loop control.

\begin{figure*}[!t]
  \centering
  \includegraphics[width=.778\linewidth]{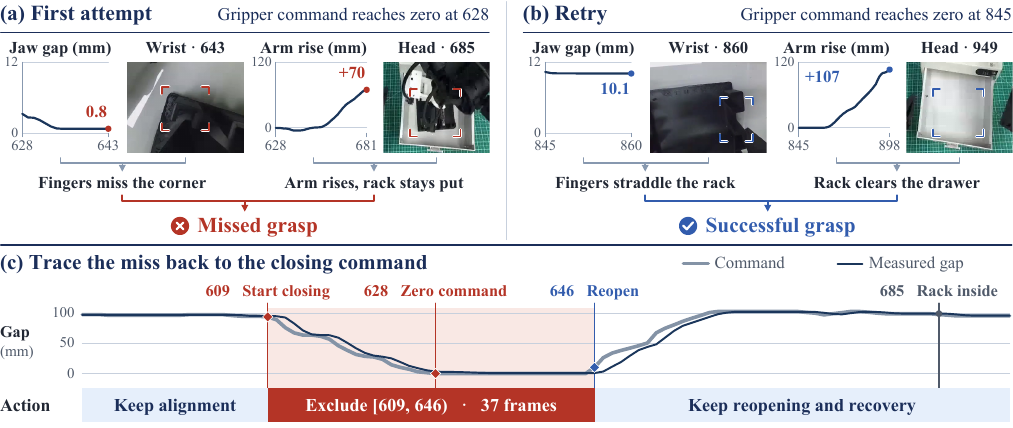}
  \captionsetup{width=.955\linewidth,skip=3pt}
  \caption{\textbf{Failure attribution in \emph{Drawer retrieval}.} After the close command, the narrow jaw gap on the first attempt contrasts with the wider gap on the retry, corroborated by wrist and head views showing empty fingers and an unmoved rack.}
  \label{fig:drawer-case}
  \par\smallskip
  \includegraphics[width=.778\linewidth]{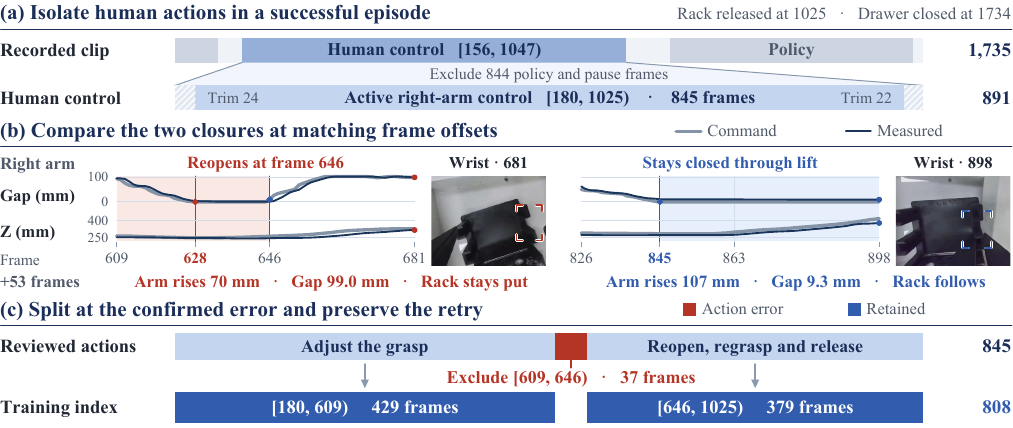}
  \caption{\textbf{Selecting corrective actions.} During the missed attempt, the gripper rises empty and reopens, whereas on the retry it lifts the rack with a grasped gap. Data QC excises the defective closure span and retains the prior adjustment and successful retry as two separate segments.}
  \label{fig:drawer-mask}
\end{figure*}

\subsection{Cross-Round Replay and Sampling (RQ3, RQ5)}
\label{sec:exp-params}

The main \texttt{Hyb-R2} run samples the full history at natural frequencies. To study replay with one corrective source, Table~\ref{tab:sampling} starts all second-round runs from \texttt{Cap-R1}. Every run includes demonstrations and new program corrections. \texttt{No-Rep} omits first-round corrections. \texttt{Uni-Rep} retains them at natural frequencies. \texttt{Rew-1} and \texttt{Rew-2} sample the same pool with fixed weights.

\paragraph{Retaining earlier corrections.}
Omitting first-round corrections drops \texttt{Random} by 1.64~pp relative to \texttt{Cap-R1} (Table~\ref{tab:sampling}), whereas replaying them in \texttt{Uni-Rep} recovers 0.96~pp and lifts average success back above \texttt{Cap-R1}. Because Round-2 corrections are collected only on failures of the stronger Round-1 policy, early failure modes already fixed in Round~1 vanish from the new pool; dropping Round-1 corrections removes the boundary anchor on those states, allowing new updates to overwrite earlier recovery behaviors---a forgetting effect~\citep{rolnick2019experience} that hurts \texttt{Random} most, though aggregate scores do not identify which individual skills changed.

\paragraph{Sampling weights.}
Under natural-frequency sampling (\texttt{Uni-Rep}), the much larger demonstration set~$\mathcal D^\dagger$ dominates minibatches and dilutes gradient updates on the compact new Round-2 corrections. At fixed pool membership and training budget, explicitly rebalancing source weights in \texttt{Rew-1} and \texttt{Rew-2} improves average success over \texttt{Uni-Rep} by 1.02 and 1.14~pp, respectively, driven mainly by \texttt{Clean}, while \texttt{Random} remains within 0.08~pp of \texttt{Cap-R1}. Because the reweighting changes two source proportions together, the experiment cannot separate their individual contributions.

\fontsize{10}{11.1}\selectfont
\subsection{Real-World Evaluation (RQ1, RQ4, RQ5)}
\label{sec:exp-real-world}

We use a dual-arm robot with head-mounted stereo cameras (Figure~\ref{fig:real-world-setup}). The five tasks require inserting a peg, hanging headphones, assembling blocks, extracting a rack and closing a drawer, and loading a cassette and pressing play (Figure~\ref{fig:real-sequences}).

\paragraph{Replay on hardware.}
Before each replay, we use the robot's left and right head cameras to detect and localize the objects. We compare their current positions with those in the first frame of the recorded trial and reposition the objects to match. The robot then executes the recorded actions $\tau_{<b}$ and pauses at the selected frame $b$ (Figure~\ref{fig:replay-ui}, \mbox{Appendix~\ref{app:replay}}). We check the robot state and object positions against the recording at $b$. If they match, we clear the action queue and transfer control to the frozen policy (\emph{Model}) or a human operator (\emph{Human}).

\fontsize{10}{11.7}\selectfont
\paragraph{Training and evaluation.}
For each task we train the $\pi_{0.5}$ behavioral cloning baseline (\texttt{BC}) on 120 demonstrations for 20,000 steps with batch size 64. The \texttt{+QC} baseline uses the same schedule after filtering the demonstrations.
Every first-round takeover variant starts from \texttt{+QC}. For Round~2, we collect failures with the combined Round~1 policy and continue training from that checkpoint. Each round uses 10,000 steps at a learning rate of $2.5\times10^{-6}$ with demonstration replay. We evaluate each policy over 20 autonomous trials per task, 100 in total (Table~\ref{tab:real_world_peg}).

\subsubsection{Takeover Timing and QC (RQ1, RQ4)}
Filtering the original demonstrations raises average success by 8~pp (Table~\ref{tab:real_world_peg}). Both single-track human variants reach the same overall average, yet specialize by task: proactive takeover leads on \emph{Peg insertion} and \emph{Drawer retrieval} where early contact errors are difficult to undo, reactive takeover leads on \emph{Cassette player} where post-error recovery remains accessible, and the two tie on \emph{Headphones} and \emph{Building~blocks}.

\begingroup\interlinepenalty=10000 The single tracks yield similar amounts of data in practice. Combining both under the same 10,000-step budget adds 13~pp over either track alone, matching the single-track score on \emph{Headphones} and adding up to three successes each on \emph{Drawer retrieval} and \emph{Cassette player}.\par\endgroup

\subsubsection{Cross-Round Gains (RQ5)}
Adding model takeovers to dual-track human corrections raises Round-1 success by 13~pp (67 of 100 trials), and continuing from this checkpoint in Round~2 yields 84 successes overall. All five tasks improve in Round~2, led by \emph{Peg insertion} ($+30$~pp) and \emph{Building blocks} ($+20$~pp).

\subsubsection{Failure Attribution and Loss Masking}
\label{sec:physical-curation}

\paragraph{Locating the failure.}
In \emph{Drawer retrieval}, the gripper command reaches zero at frames~628 and~845 (Figure~\ref{fig:drawer-case}). We align arm signals (Figure~\ref{fig:drawer-signals}) and both views at $30\,\mathrm{Hz}$. The wrist view shows the fingers missing the corner, then straddling it on the retry. The arm rises both times, but only the second lift moves the rack. We leave ambiguous cases unlabeled.

\paragraph{Selecting training targets.}
We excise the failed grasp and empty lift ($[609, 646)$) and retain the prior adjustment and successful retry as two separate segments totaling 808 frames (Figure~\ref{fig:drawer-mask}). Because Eq.~\eqref{eq:segment-mask} restricts each 50-action chunk to its starting segment, a chunk beginning at frame~600 supervises only frames 600--608 and assigns zero loss to the remaining 41 offsets---including those falling into the next segment---preventing the policy from bridging across the removed defect.
\par
\endgroup

\section{Conclusion}

We presented \method, a recursive post-training framework that turns a policy's own failures into clean demonstrations of both prevention and recovery. By replaying failed rollouts at both pre-error and error-onset states, \method collects complementary proactive and reactive continuations, masks pre-takeover prefixes and local defects, and iteratively updates the policy with demonstrations and historical corrections. Across all 50 RoboTwin~2.0 tasks, two rounds improve $\pi_{0.5}$ by 12.60~pp on \texttt{Clean} and 13.40~pp on \texttt{Random} (reaching 70.21\% average success), while ablations confirm the necessity of dual-track timing, prefix exclusion, segment-level quality control, and historical replay. On five physical bimanual tasks, average success rises from 14\% to 84\%, with dual-track human takeovers matching or surpassing the stronger single track on every task.

\par
\ifdim\dimexpr\pagegoal-\pagetotal\relax<8\baselineskip
  \newpage
\fi
\begingroup
\fontsize{9}{10.42}\selectfont\raggedright
\interlinepenalty=10000
\setlength{\bibsep}{3.25pt plus .4pt minus .4pt}

\endgroup

\newpage
\appendix
\onecolumn
\raggedbottom
\setlength{\intextsep}{6pt}
\captionsetup{skip=4pt}
\section{Corrective Takeovers and Segment Selection in Simulation}
\label{app:planner-feedback}

We align source-policy commands and program logs at the takeover step $b$. These examples illustrate how a program resumes a task and how the Data QC Agent selects training targets. Section~\ref{sec:continuations} describes how the Repair Agent validates program changes.

We reconstruct source timestamps from saved joint commands and the bimanual control loop. Program timestamps come from controller logs.

\begin{figure}[H]

\centering
\includegraphics[width=.96\linewidth]{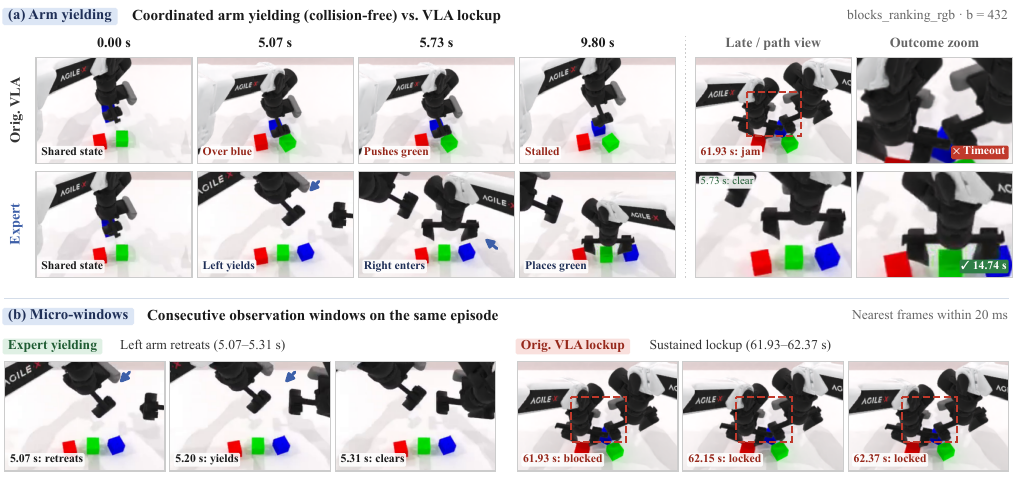}
\caption{\textbf{Making room for the other arm.} (a)~In \texttt{blocks\_ranking\_rgb}, the policy locks both arms and times out, whereas the program first withdraws the left arm and completes the task. (b)~Aligned consecutive frames show how the two motions diverge.}
\label{fig:app-yielding}
\end{figure}

\begin{figure}[H]

\centering
\includegraphics[width=.96\linewidth]{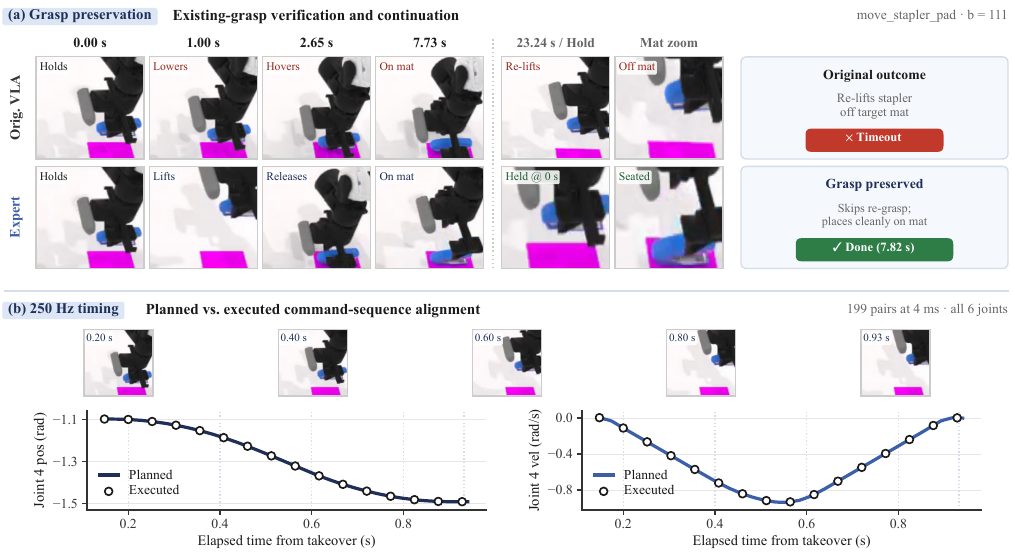}
\caption{\textbf{Preserving a grasp.} (a)~In \texttt{move\_stapler\_pad}, the program keeps the existing grasp and places the stapler cleanly, whereas the original policy lifts it off the mat again. (b)~Planned versus issued lift commands over time.}
\end{figure}

\begin{figure}[H]
\centering
\includegraphics[width=.93\linewidth]{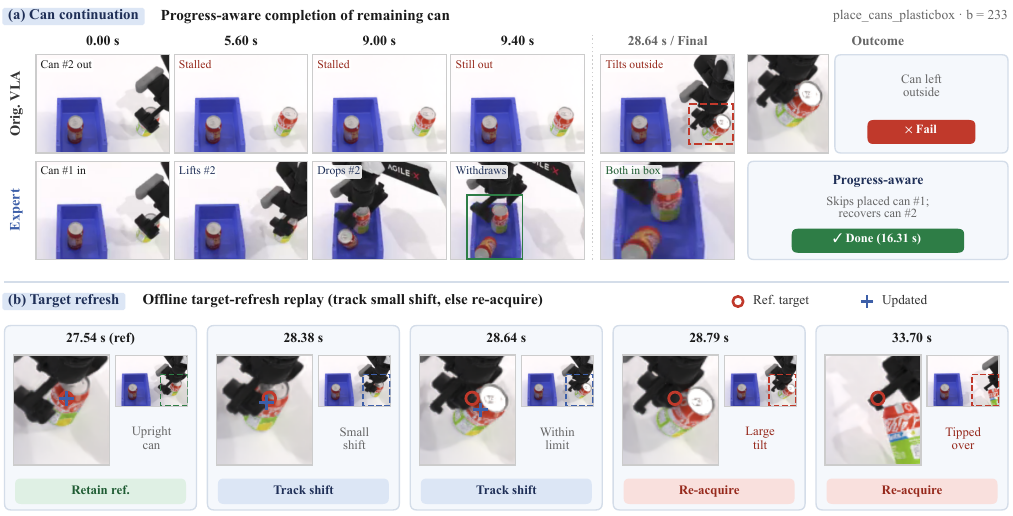}
\caption{\textbf{Continuing a partially completed task.} (a)~In \texttt{place\_cans\_plasticbox}, the expert leaves the first can in the box and places the second, whereas the original policy stalls. (b)~Offline rule replay tracks small target shifts and triggers re-acquisition once the can tilts noticeably or tips over.}
\label{fig:app-can-refresh}
\end{figure}

\clearpage
\paragraph{Resuming a partially completed task.}
In Figure~\ref{fig:app-can-refresh}a, the robot has already placed one can in the box at takeover. The program leaves that can in place and plans only the second placement. Figure~\ref{fig:app-can-refresh}b shows a separate offline replay of the rule for updating the grasp target as the remaining can moves.

\begin{figure}[H]
\centering
\includegraphics[width=\linewidth]{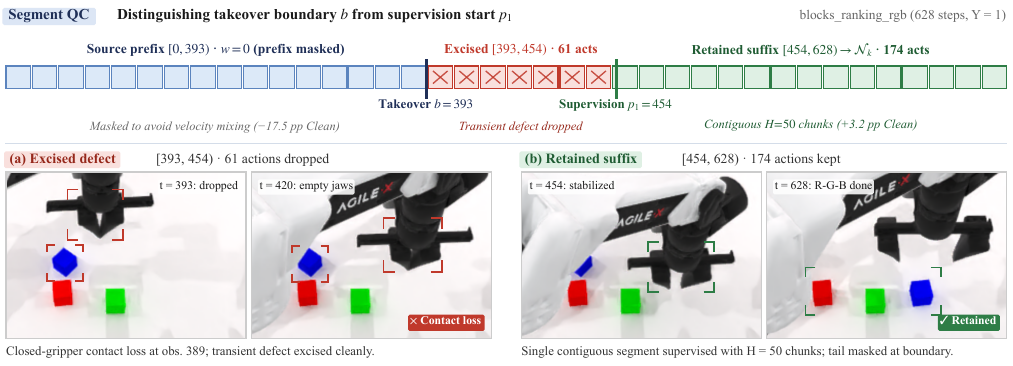}
\caption{\textbf{Contact loss, takeover, and supervision in \texttt{blocks\_ranking\_rgb}.} (a)~Contact is lost shortly before control changes hands at takeover. (b)~The first retained training segment begins once the block stabilizes.}
\label{fig:segment-qc-insight}
\end{figure}

\paragraph{Selecting targets after a takeover.}
Figure~\ref{fig:segment-qc-insight} highlights the distinction between physical defect onset and takeover timing. A retrospective QC check detects contact loss and the subsequent drop within the replayed prefix, shortly before control transfers at takeover~$b$ (Table~\ref{tab:qc-taxonomy}). Because the takeover rule in Section~\ref{sec:corrective-demonstrations} relies on the error onset $\ell_\tau$ from failure attribution, this QC timestamp alone does not determine $\ell_\tau$ or imply a fixed delay.

The replayed prefix is already masked from the loss, and QC further excludes the unstable post-takeover span until the block settles. For any action chunk that starts near the end of a retained segment, Eq.~\eqref{eq:segment-mask} assigns zero weight to offsets extending beyond the segment boundary.

\clearpage
\begingroup
\setlength{\intextsep}{10pt}
\section{Implementation Details, Hyperparameters, and Reproducibility Protocol}
\label{app:repro}

Table~\ref{tab:hyperparams} summarizes the simulation protocol. Section~\ref{sec:exp-real-world} gives the separate physical training schedules. We evaluate the policy autonomously in both settings.

\begin{table}[H]
\centering
\fontsize{10}{12}\selectfont
\caption{\textbf{Simulation training, collection and validation settings.}}
\label{tab:hyperparams}
\vspace{4pt}
\setlength{\tabcolsep}{8pt}
\renewcommand{\arraystretch}{1.39}
\begin{tabular}{@{}>{\raggedright\arraybackslash}p{.337\linewidth}>{\raggedright\arraybackslash}p{\dimexpr.663\linewidth-2\tabcolsep\relax}@{}}
\toprule
\textbf{Component / Setting} & \textbf{Value} \\
\midrule
\multicolumn{2}{@{}>{\columncolor{hlrow}[0pt][0pt]}l@{}}{\hspace{4pt}\textbf{Policy Backbone and Optimization}} \\
VLA backbone \& objective & $\pi_{0.5}$~\citep{intelligence2025pi05},\newline conditional flow matching~\citep{lipman2023flow} \\
Action-chunk horizon / execution stride & $H = 50$ / $H_{\mathrm{exec}} = 10$ (synchronous chunked execution) \\
Base schedule ($\mathcal D$) & 60,000 steps with 1,000 warmup steps to $2.5\times 10^{-5}$, \newline then cosine decay to $2.5\times 10^{-6}$ \\
Post-training per simulation round & 20,000 steps at $2.5\times 10^{-6}$, \newline fresh optimizer, batch size 256, EMA decay 0.99 \\
Segment boundary handling & Retained interval $[p,q)$ with mask $w_{t,\delta}=\mathbf{1}\!\left\{p \leq t+\delta < q\right\}$ \\
\midrule
\multicolumn{2}{@{}>{\columncolor{hlrow}[0pt][0pt]}l@{}}{\hspace{4pt}\textbf{Benchmark, Verifiable Replay, and Dual-Track Collection}} \\
Benchmark \& robot platform & RoboTwin~2.0~\citep{chen2025robotwin2} (all 50 tasks),\newline ALOHA--AgileX~\citep{zhao2023learning} \\
Simulation benchmark & 100 trials per task and policy in each regime (\texttt{Clean} and \texttt{Random}) \\
Training rollout caps per task & $N_{\max} = 200$ rollouts or $M_{\mathrm{fail}} = 50$ failures on disjoint training seeds~$\mathcal{Z}_g$ \\
Track~1 Stage~1 (fixed backtracking) & Up to 5 near-anchor offsets $\ell_\tau - 5j$ ($j \in \{1,\dots,5\}$, clamped at 0) \\
Track~1 Stage~2 (agent fallback) & Triggered only if Stage~1 fails; ordered list $\mathcal{B}_{\mathrm{agent}}(\tau)$ with $L_\tau < 3$ \\
Track~2 (failure recovery) & Independent identical-state resets at $b = \ell_\tau$, cap $K_{\mathrm{rec}} = 3$ \\
Program validation & On a fixed 20\% split $\mathcal{V}_g^{\mathrm{prog}}$, require $\Score_g(\tilde{P}_g) > \Score_g(P_g)$ \\
Programmatic controller rate & $250\,\mathrm{Hz}$ planned position--velocity profiles ($4\,\mathrm{ms}$ interval) \\
\bottomrule
\end{tabular}
\end{table}

\paragraph{Task-level gains and paired analysis.}
We evaluate 100 trials per task and policy in each regime, then pair policies by task (Figure~\ref{fig:p0-task-gains} and Table~\ref{tab:repro-stats}). Bootstrap intervals describe the mean of the 50 paired differences. The two-sided Wilcoxon signed-rank test ranks the nonzero differences by absolute size and uses their signs. These summaries can give different conclusions. For QC on \texttt{Random}, the bootstrap interval for the mean is $[0.12,3.80]$~pp, while the signed-rank test gives $p=0.104$. On \texttt{Clean}, the corresponding test gives $p=0.0153$.

\begin{table}[H]
\centering
\footnotesize
\caption{\textbf{Task-paired success-rate differences across all 50 RoboTwin~2.0 tasks.} $\Delta$ and 95\% CIs are in percentage points (task-bootstrap draws); $p$ is two-sided Wilcoxon signed-rank; W/T/L counts task wins, ties, and losses.}
\label{tab:repro-stats}
\vspace{4pt}
\setlength{\tabcolsep}{8.35pt}
\renewcommand{\arraystretch}{1.45}
\begin{tabular}{lrrrrrr}
\toprule
& \multicolumn{3}{c}{\texttt{Clean}} & \multicolumn{3}{c}{\texttt{Random}} \\
\cmidrule(lr){2-4}\cmidrule(l){5-7}
Contrast & $\Delta$ [95\% CI] & $p$ & W/T/L & $\Delta$ [95\% CI] & $p$ & W/T/L \\
\midrule
\rowcolor{hlrow}
\textbf{Hyb-R1 vs.\ Base} & \textbf{9.48 [5.08, 14.26]} & $\mathbf{2.56{\times}10^{-6}}$ & \textbf{37/5/8} & \textbf{9.34 [6.26, 12.58]} & $\mathbf{2.97{\times}10^{-6}}$ & \textbf{36/4/10} \\
Cap-R1 vs.\ Base & 7.56 [2.28, 13.02] & 0.00192 & 33/3/14 & 10.54 [7.10, 14.08] & $2.29{\times}10^{-6}$ & 38/3/9 \\
Hyb-R1 vs.\ w/o QC & 3.24 [0.92, 5.76] & 0.0153 & 28/8/14 & 1.92 [0.12, 3.80] & 0.104 & 26/5/19 \\
Hyb-R1 vs.\ w/ Prefix & 17.52 [13.36, 21.80] & $3.64{\times}10^{-8}$ & 42/3/5 & 6.64 [3.88, 9.64] & $6.96{\times}10^{-5}$ & 35/3/12 \\
\bottomrule
\end{tabular}
\end{table}

\clearpage
\endgroup
\setlength{\intextsep}{6pt plus 1pt minus 1pt}
\setlength{\parskip}{3pt plus .5pt minus .5pt}
\captionsetup{skip=4pt}
\newcolumntype{P}[1]{>{\raggedright\arraybackslash}p{#1}}
\section{Offline Agent Specifications and Data Quality-Control Schema}

Table~\ref{tab:agent-specs} separates the four offline roles. The Repair Agent coordinates takeovers through Model or Program in simulation and Model or Human on hardware. In simulation, it also revises and validates task programs between batches. The deployed policy runs independently.

\begin{table}[H]
\centering
\footnotesize
\caption{\textbf{Offline agents, memory access and verification.} R/W denotes read and write access.}
\label{tab:agent-specs}
\setlength{\tabcolsep}{4pt}
\renewcommand{\arraystretch}{1.1}
\begin{tabular*}{\linewidth}{@{\extracolsep{\fill}}P{1.14in}P{1.46in}P{0.78in}P{1.32in}P{1.55in}@{}}
\toprule
\textbf{Agent} & \textbf{Inputs} & \textbf{Memory} & \textbf{Output} & \textbf{Verification Gate} \\
\midrule
1. Failure Attribution & Failed rollout $\tau$ (multi-view RGB, poses, contacts) & R/W $\mathcal{M}_g^{\mathrm{err}}$ & Interval $\mathcal{I}_\tau = [\ell_\tau, u_\tau]$ or \emph{abstain} & Evidence sufficiency check (abstains if ambiguous) \\[1.6pt]
\addlinespace[2.4pt]
2. Takeover Selection & Pre-anchor history, attribution output $\mathcal{I}_\tau$ (only if fixed offsets fail) & Read $\mathcal{M}_g^{\mathrm{err}}$ & Ordered fallback list $\mathcal{B}_{\mathrm{agent}}(\tau)$ ($L_\tau < 3$) & Index bounds, contact check, closed-loop $Y=1$ \\[1.6pt]
\addlinespace[2.4pt]
3. Repair Agent & Verified state, batch logs, planning failures and contacts & R/W $\mathcal{M}_g^{\mathrm{prog}}$ & Continuation $\eta_{\tau,b}^e$ and, in simulation, revised program $\tilde P_g$ & Task success for continuations. Program revisions must improve on the same 20\% validation split. \\[1.6pt]
\addlinespace[2.4pt]
4. Data QC & Successful continuations $\eta_{\tau,b}^e$ and trial context & R/W $\mathcal{M}_g^{\mathrm{err}}$ & Valid contiguous segments & Review local defects and mask excluded actions \\
\bottomrule
\end{tabular*}
\end{table}

Table~\ref{tab:qc-taxonomy} gives representative rules from the 18 defect categories used by the Data QC Agent.

\begin{table}[H]
\centering
\footnotesize
\caption{\textbf{Evidence, timing and action selection for representative defects.}}
\label{tab:qc-taxonomy}
\setlength{\tabcolsep}{4pt}
\renewcommand{\arraystretch}{1.1}
\begin{tabular*}{\linewidth}{@{\extracolsep{\fill}}P{1.42in}P{1.77in}P{1.40in}P{1.72in}@{}}
\toprule
\textbf{Category / Family} & \textbf{Detection Evidence} & \textbf{Temporal Boundary} & \textbf{Cleaning Action} \\
\midrule
Contact loss during commanded closure (Fig.~\ref{fig:segment-qc-insight}) & Contact absent for $\geq 3$ observations with a drop of $\geq 4$\,cm (here 6.34\,cm) & Raw contact loss at 389, handoff at 393, stability at 454 & Mask the prefix, exclude $[393,454)$ and supervise $[454,628)$ \\[1.6pt]
\addlinespace[2.4pt]
Ineffective / missed grasp & Multi-view RGB (head + wrist), empty jaw closure, zero object lift & Approach/closure start to verified grasp or retry reset & Excise defective span; retain valid segments $[p,q)$ with mask $w_{t,\delta}$ \\[1.6pt]
\addlinespace[2.4pt]
Unintended collision / arm lockup & Inter-arm or obstacle contact impulse, sudden pose displacement & First anomalous contact step to clearance / recovery & Excise collision span; log defect pattern into $\mathcal{M}_g^{\mathrm{err}}$ \\[1.6pt]
\addlinespace[2.4pt]
Stall / oscillation / hesitation & Near-zero end-effector progress or repeated reversals across frames & Stall onset to resumed monotonic task progress & Excise stagnant span; retain clean contiguous segments \\[1.6pt]
\addlinespace[2.4pt]
Placement misalignment / slip & Target pose offset or slip during release verified via state/RGB & Misaligned release onset to stabilized re-placement & Excise flawed release window; keep clean recovery suffix \\
\bottomrule
\end{tabular*}
\end{table}

\begin{figure}[H]
  \centering
  \includegraphics[width=.96\linewidth]{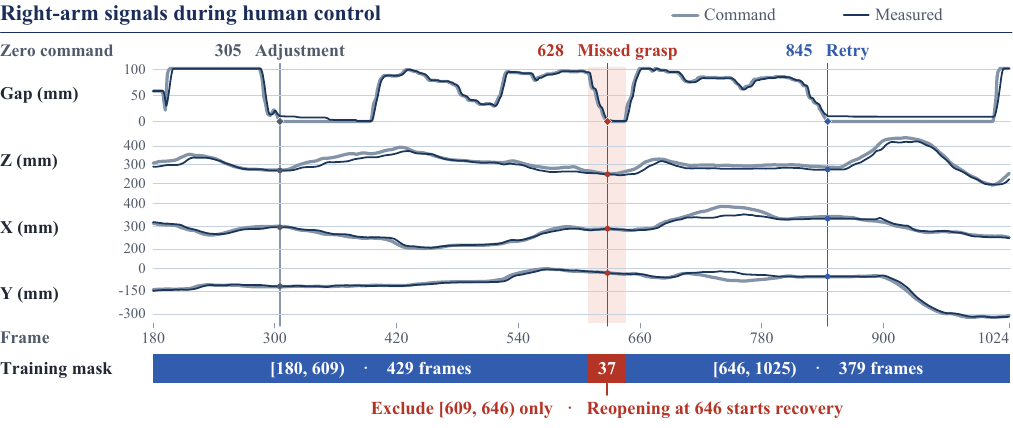}
  \caption{\textbf{Interpreting the gripper command in \emph{Drawer retrieval}.} The command drops to zero multiple times; paired camera views identify the missed grasp while retaining the prior adjustment and the successful retry.}
  \label{fig:drawer-signals}
\end{figure}

\clearpage
\begingroup
\setlength{\parskip}{3pt plus .5pt minus .5pt}
\captionsetup[figure]{skip=3pt}
\fontsize{10}{11}\selectfont
\section{Physical Workspaces, Trajectory Replay and Recovery}
\label{app:real-robot}

\subsection{Resetting the scene and replaying a trial}
\label{app:replay}
\begingroup
\setlength{\parskip}{4pt}
\setlength{\intextsep}{12pt}
\fontsize{10}{12.4}\selectfont
In the original \emph{Peg insertion} trial, the gripper misses the peg (Figure~\ref{fig:replay-ui}). For a proactive takeover, we pause replay shortly before the error. If none of the fixed control-step offsets yields a successful continuation, the Takeover Selection Agent can propose up to two other steps before the error (Section~\ref{sec:takeovers}).

\begin{figure}[H]
  \centering
  \begin{minipage}{.815\linewidth}
    \captionsetup{skip=6pt}
    \centering
    \input{figure_sources/real_robot/replay.tex}
    \caption{\textbf{Real-robot replay for \emph{Peg insertion}.} The \href{https://wozengyi.github.io/RoboITT/\#replay}{workbench} displays the initial stereo pair. The close-ups below come from the original left-camera recording. Replay stops at the middle frame.}
    \label{fig:replay-ui}
  \end{minipage}
\end{figure}

\paragraph{Restoring the initial layout.}
We use the head-mounted stereo cameras to locate the peg and socket. Before each replay, we reposition both objects to match their locations in the first frame of the recording.

\paragraph{Replaying the trajectory.}
We select the target frame in the 30\,Hz recording and choose \emph{Pause only}. The robot executes the recorded commands and stops at that frame.

\paragraph{Checking the replayed state.}
We compare the arm configuration with the robot log and the object positions with the stereo images at the target frame. If both match, we clear the action queue and transfer control to the frozen policy or a human operator (Section~\ref{sec:exp-real-world}).

\par\endgroup
\clearpage
\subsection{Workspaces and recovery sequences}
\setlength{\intextsep}{8pt}
\fontsize{10}{12}\selectfont
Four tasks share a tabletop station. \emph{Drawer retrieval} uses a separate station with a drawer and a rack. Figure~\ref{fig:workspace-traces} shows both workspaces and the arm trajectories from two training recordings.

\begin{figure}[H]
  \centering
  \includegraphics[width=.98\linewidth]{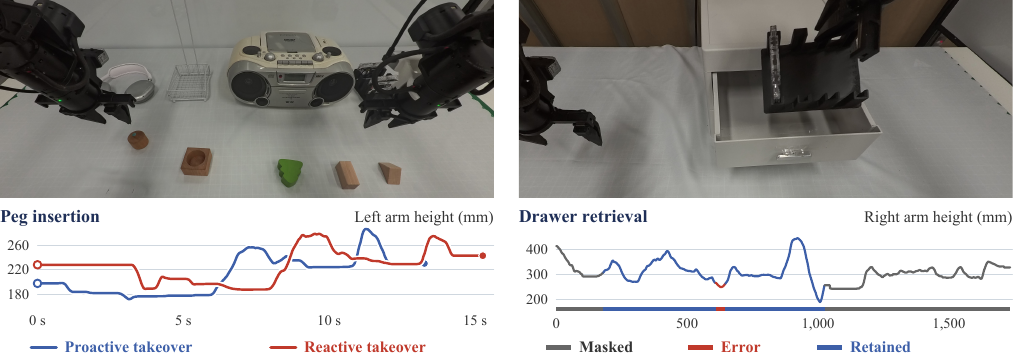}
  \caption{\textbf{Physical workspaces and training signals.} The left plot compares arm height during proactive and reactive takeovers in \emph{Peg insertion}. The right plot marks the missed grasp and the actions retained in \emph{Drawer retrieval}.}
  \label{fig:workspace-traces}
\end{figure}

\paragraph{Time alignment.}
We align the 30\,Hz peg traces at the estimated start of human control. The drawer trace is indexed by frame from a separate training recording, with the defective closure span removed by quality control (Figure~\ref{fig:drawer-mask}).

\paragraph{Prevention and recovery.}
In the reactive \emph{Peg insertion} trial (Figure~\ref{fig:real-contact}), the gripper approaches the peg, closes on its edge and lifts empty. The operator reopens the gripper, grasps the displaced peg and inserts it. In a separate proactive trial, the operator guides the gripper before contact.

\begin{figure}[H]
  \centering
  \includegraphics[width=.98\linewidth]{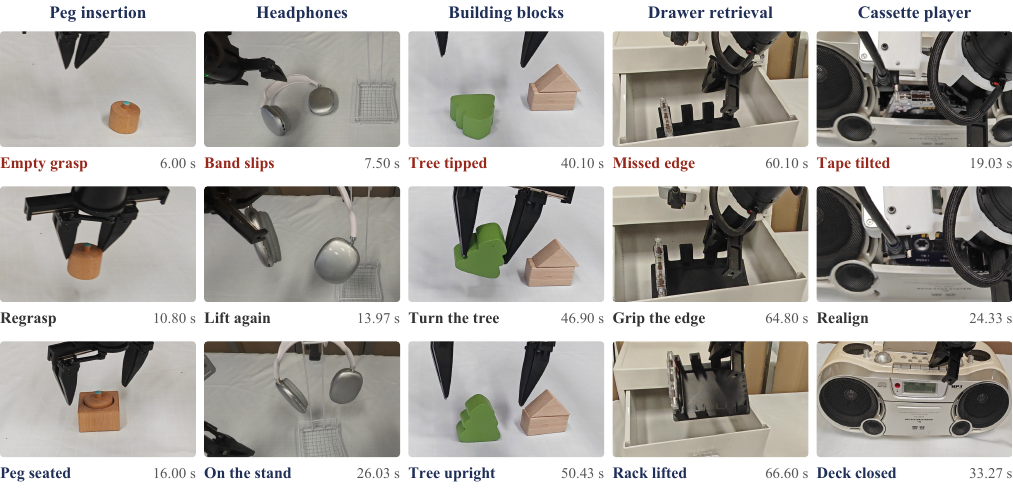}
  \caption{\textbf{Recovery across the five physical tasks.} Read each column from top to bottom. Each clip has its own time origin. All five trials are independent of the recording in Figure~\ref{fig:replay-ui}.}
  \label{fig:real-contact}
\end{figure}

\paragraph{Task completion.}
A clip may end after the recovery step. Evaluation requires the robot to finish the entire task, including closing the drawer after extracting the rack and pressing play after closing the cassette deck.

\par\endgroup

\clearpage
\section{Dual-Track Post-Training Algorithm}

Each track starts with an independent replay of the same failed trial (Section~\ref{sec:method}). In simulation, $\Replay$ resets the original scene seed. On hardware, the operator restores the scene and the robot replays the recorded commands (Figure~\ref{fig:replay-ui}). In both settings we verify each candidate state before transferring control. A proactive success leaves the reactive attempt available.

\begin{algorithm}[H]
\caption{Dual-track collection and recursive VLA post-training}
\label{alg:main}
\fontsize{9}{11.1}\selectfont
\setlength{\algorithmicindent}{1em}
\begin{algorithmic}[1]
\REQUIRE Initial policy $\pi_{\theta_0}$, demonstrations $\mathcal D_{\mathrm{demo}}$, $K$ rounds, recovery cap $K_{\mathrm{rec}}=3$. In simulation, use training seeds $\{\mathcal Z_g\}$, caps $N_{\max}=200$ and $M_{\mathrm{fail}}=50$, and, for program takeover, initial programs $\{P_g^{\mathrm{init}}\}$ and per-task validation splits $\{\mathcal V_g^{\mathrm{prog}}\}$.
\ENSURE Post-trained policy $\pi_{\theta_K}$ (and accepted task programs $\{P_g\}$ if programmatic).
\STATE Initialize $\mathcal{M}_g^{\mathrm{err}} \leftarrow \emptyset$, $\mathcal{M}_g^{\mathrm{prog}} \leftarrow \emptyset$, $P_g \leftarrow P_g^{\mathrm{init}}$ (if programmatic) for each task $g$.
\FOR[VLA post-training round]{$k = 0, \dots, K-1$}
    \STATE \AlgStage{// Stage 1 (Attribute): Budgeted Rollout Collection and Offline Attribution}
    \STATE Collect trials $\mathcal T_k=\mathcal S_k\cup\mathcal F_k$ with $\pi_{\theta_k}$. In simulation stop at $M_{\mathrm{fail}}$ failures or $N_{\max}$ trials per task on $\mathcal Z_g$.
    \STATE Failure Attribution Agent localizes $\mathcal{I}_\tau = [\ell_\tau, u_\tau]$ for localizable $\tau \in \mathcal{F}_k$ and updates $\mathcal{M}_g^{\mathrm{err}}$; set $\mathcal{C}_k \leftarrow \emptyset$.
    \FOR[Batch $m$, programs fixed within batch]{each collection batch $\mathcal{U}_{k,m} \subseteq \mathcal{F}_k$}
        \STATE Configure Model and Program in simulation or Model and Human on hardware. Model uses frozen $\pi_{\theta_k}$.
        \FOR{each configured executor $E_e$}
        \FOR{each localized failure $\tau \in \mathcal{U}_{k,m}$ of task $g$}
            \STATE \AlgStage{// Stage 2a (Branch \& Recover): Proactive Takeover Track ($0 \le b < \ell_\tau$, independent of Track~2)}
            \IF{$\ell_\tau > 0$}
                \STATE $\text{pro\_ok} \leftarrow \text{false}$.
                \FOR[Fixed nearest-to-far backtracking]{$b \in \mathcal{B}_{\mathrm{fixed}}(\tau)$}
                    \STATE $s_b \leftarrow \Replay(\tau, b)$; \textbf{if} verification fails \textbf{then continue}; $\eta \leftarrow \Rollout(E_e; s_b, g)$.
                    \STATE \textbf{if} native task success ($Y = 1$) \textbf{then} add $(\tau, b, e, \eta)$ to $\mathcal{C}_k$; $\text{pro\_ok} \leftarrow \text{true}$; \textbf{break}.
                \ENDFOR
                \IF{\textbf{not} $\text{pro\_ok}$}
                    \STATE Takeover Selection Agent reads $\mathcal{I}_\tau$ and $\mathcal{M}_g^{\mathrm{err}}$ to propose fallback list $\mathcal{B}_{\mathrm{agent}}(\tau)$ ($L_\tau < 3$).
                    \FOR{$b \in \mathcal{B}_{\mathrm{agent}}(\tau)$ (passing index and contact checks)}
                        \STATE $s_b \leftarrow \Replay(\tau, b)$; \textbf{if} verification fails \textbf{then continue}; $\eta \leftarrow \Rollout(E_e; s_b, g)$.
                        \STATE \textbf{if} native task success ($Y = 1$) \textbf{then} add $(\tau, b, e, \eta)$ to $\mathcal{C}_k$; \textbf{break}.
                    \ENDFOR
                \ENDIF
            \ENDIF
            \STATE \AlgStage{// Stage 2b (Branch \& Recover): Failure Recovery Track ($b = \ell_\tau$, independent of Track~1)}
            \FOR[Identical-state reset; prior failures never alter $s_{\ell_\tau}$]{$r = 1, \dots, K_{\mathrm{rec}}$}
                \STATE $s_{\ell_\tau} \leftarrow \Replay(\tau, \ell_\tau)$; \textbf{if} verification fails \textbf{then continue}; $\eta \leftarrow \Rollout(E_e; s_{\ell_\tau}, g)$.
                \STATE \textbf{if} native task success ($Y = 1$) \textbf{then} add $(\tau, \ell_\tau, e, \eta)$ to $\mathcal{C}_k$; \textbf{break}.
            \ENDFOR
            \STATE \textbf{if} programmatic executor is active \textbf{then} log dual-track outcomes and diagnostics for $\tau$ into $\mathcal{M}_g^{\mathrm{prog}}$.
        \ENDFOR
        \ENDFOR
        \IF{the batch used a simulation program}
            \FOR{each task $g$ in the batch}
                \STATE The Repair Agent revises $P_g$ to $\tilde P_g$ using batch feedback and $\mathcal M_g^{\mathrm{prog}}$ and tests both versions on $\mathcal V_g^{\mathrm{prog}}$.
                \STATE Adopt $\tilde P_g$ only if $\Score_g(\tilde P_g)>\Score_g(P_g)$. Log the result in $\mathcal M_g^{\mathrm{prog}}$.
            \ENDFOR
        \ENDIF

    \ENDFOR
    \STATE \AlgStage{// Stages 3 \& 4 (Curate \& Update): Segment QC and Cross-Round Policy Update}
    \STATE The Data QC Agent reviews $\mathcal C_k$, masks the replayed prefixes, excludes defective actions and updates $\mathcal M_g^{\mathrm{err}}$.
    \STATE Deduplicate retained segments to obtain $\mathcal N_k$ with masks from Eq.~\eqref{eq:segment-mask}.
    \STATE Form $\mathcal D_{\mathrm{pool}}^{(k)}\leftarrow \mathcal D_{\mathrm{demo}}\cup\bigcup_{i=0}^{k}\mathcal N_i$ (Eq.~\eqref{eq:corrective-pool}). Starting from $\theta_k$, optimize $L_k$ on this pool to obtain $\theta_{k+1}$ (Eq.~\eqref{eq:vla-sft-masked}).
\ENDFOR
\STATE \textbf{return} $\pi_{\theta_K}$ (and $\{P_g\}$ if programmatic).
\end{algorithmic}
\end{algorithm}

\end{document}